\documentclass{cas-dc}
\usepackage[authoryear]{natbib} 
\usepackage{setspace}
\usepackage{enumitem}
\usepackage{csquotes}
\usepackage{stfloats}
\usepackage{graphicx}

\usepackage{tabto}
\usepackage{supertabular}
\usepackage{caption}
\usepackage{float}
\usepackage{booktabs}    
\usepackage{multirow}    
\usepackage{geometry}
\usepackage{fancyhdr}
\usepackage{amsmath}
\usepackage{amssymb}
\usepackage{mathtools}
\usepackage{amsthm}
\usepackage{xcolor}
\usepackage{algorithm}   
\usepackage{algorithmic} 
\usepackage{subcaption}
\DeclareUnicodeCharacter{2212}{-} 
\def\tsc#1{\csdef{#1}{\textsc{\lowercase{#1}}\xspace}} 
\tsc{WGM}
\tsc{QE}
\tsc{EP}
\tsc{PMS}
\tsc{BEC} 
\tsc{DE}

\makeatletter
\def\ps@first{%
  \let\@oddhead\@empty
  \let\@evenhead\@empty
  \def\@oddfoot{} 
  \let\@evenfoot\@oddfoot
}
\makeatother

\begin{document}
\singlespacing
\let\WriteBookmarks\relax 

\newgeometry{
    top=2cm,
    bottom=2cm,
    left=1.5cm,
    right=1.75cm,
    footskip=0pt
}

\shortauthors{Rathinaraja Jeyaraj et~al.}

\title[mode=title]{HMS: Bounded Harmonic-Mean Parameter Perturbations for Stochastic Regression Optimization}

\author[1]{Rathinaraja Jeyaraj}

\author[1]{Barathi Subramanian}

\author[2]{Hemanth Thulasiraman}

\author[3]{Aryan Jain}

\author[4]{Anand Paul}
\cormark[1]
\ead{apaul4@lsuhsc.edu}

\cortext[1]{Corresponding author}

\affiliation[1]{organization={Stanford University},
    city={Stanford},
    state={CA},
    postcode={94305},
    country={USA}}

\affiliation[2]{organization={University of Maryland},
    city={College Park},
    state={MD},
    postcode={20742},
    country={USA}}

\affiliation[3]{organization={National University of Singapore},
    postcode={117417},
    country={Singapore}}

\affiliation[4]{organization={Louisiana State University HSC},
    city={New Orleans},
    state={LA},
    postcode={70112},
    country={USA}}

\begin{abstract}
Stochastic gradient descent (SGD) and its adaptive variants are widely used for optimizing machine learning models. However, their performance in regression tasks can be sensitive to limited training data and stochastic gradient variability. To address these challenges, we propose the Harmonic Mean-based Scalar (HMS), a lightweight, history-dependent parameter perturbation mechanism that can be integrated into SGD-family optimizers without modifying their underlying gradient computations. HMS constructs an elementwise correction from the regularized harmonic mean of consecutive parameter magnitudes and applies a direction-dependent perturbation controlled by a decaying scaling factor. Theoretical analysis establishes bounds on the correction magnitude and characterizes its asymptotic behavior under explicit assumptions. Experimental evaluations across 13 SGD-family optimizers, multiple regression datasets, and model architectures demonstrate reductions in test mean squared error with approximate mean improvements of 8\%. The results indicate that HMS can improve regression performance across different optimization settings while preserving the gradient computations of the underlying optimizers.
\end{abstract}


\maketitle

\section{Introduction} 

Regression is a fundamental task in statistical modelling and machine learning, with applications in financial forecasting, energy prediction, healthcare, and scientific and engineering systems. Classical regression methods provide interpretable relationships between input variables and continuous responses, whereas neural networks extend this capability to nonlinear functions and high-dimensional feature spaces. In these models, predictive accuracy depends not only on the representational capacity of the model but also on the effectiveness of the optimization algorithm used to estimate its parameters \citep{kingma2015adam,ruder2016overview}. Optimization becomes particularly challenging when stochastic gradient estimates exhibit substantial variability \citep{duchi2011adaptive,qian2020impact} due to limited observations. Under such conditions, parameter updates can exhibit oscillatory behavior, slow progress, or sensitivity to selection of learning-rates \citep{qian1999momentum,liu2021radam}. These considerations motivate the continued development of effective optimization methods for regression learning. 

Stochastic gradient descent (SGD) remains a widely adopted approach to optimize regression models due to its computational efficiency and scalability to large datasets \citep{zinkevich2003online,ruder2016overview}. By estimating gradients from individual samples or mini-batches, SGD reduces the computational cost per update compared with full-batch gradient descent \citep{duchi2011adaptive,qian2020impact}. However, stochastic gradient estimates introduce variability into the update sequence, and optimization behavior depends on the learning-rate schedule and gradient noise \citep{qian2020impact,liu2021radam}. Several optimizer families have been developed to address these challenges. Classical momentum and Nesterov accelerated gradient (NAG) incorporate historical update information to modify the optimization direction \citep{qian1999momentum,ruder2016overview}. Adaptive methods such as AdaGrad, RMSprop, and AdaDelta adjust parameter-wise step sizes using accumulated or exponentially weighted gradient statistics \citep{duchi2011adaptive,hinton2012rmsprop,zeiler2012adadelta}. Adam combines first- and second-moment estimation, while NAdam, AdamW, RAdam, and AMSGrad introduce modifications involving Nesterov momentum, decoupled weight decay, adaptive learning-rate variance, and convergence properties, respectively \citep{kingma2015adam,dozat2016nadam,loshchilov2019adamw,liu2021radam,reddi2018amsgrad}. Other approaches include AdaMax, which employs an infinity-norm-based adaptive update, averaged SGD (ASGD), which aggregates parameter iterates, and resilient backpropagation (Rprop), which adapts update magnitudes using gradient-sign information \citep{kingma2015adam,polyak1992averaging,ruder2016overview}.

Beyond conventional gradient-based updates, several methods exploit information from parameter trajectories to modify optimization behavior. Polyak--Ruppert averaging and stochastic weight averaging (SWA) construct averaged parameter estimates from optimization iterates, with theoretical and empirical evidence supporting their benefits under appropriate conditions \citep{polyak1992averaging,izmailov2018averaging,wei2025weighted}. Exponential moving averages (EMA) provide a related mechanism by assigning greater weight to recent parameter estimates \citep{tarvainen2017meanteacher}. Lookahead combines multiple updates of a base optimizer with periodic interpolation between fast and slow parameter sequences to modify optimization trajectories \citep{zhang2019lookahead}. Related studies have examined parameter averaging from an objective-smoothing perspective \citep{nitanda2024parameter}, while stochastic Polyak step-size methods adapt step sizes using objective-related information \citep{oikonomou2025sps}. 

In regression tasks involving limited observations, stochastic gradient estimates may exhibit substantial variability, leading to fluctuations in the direction and magnitude of parameter updates, particularly under mini-batch training. Consequently, the performance of SGD-family optimizers depends on the characteristics of the optimization problem and may vary across datasets and model architectures. Although momentum and adaptive learning-rate mechanisms exploit historical gradient information to regulate parameter updates, their effectiveness remains sensitive to optimizer configurations and the underlying objective. Moreover, adaptive gradient scaling may improve optimization efficiency without necessarily yielding better predictive performance. Previous studies have shown that adaptive methods can exhibit different generalization behavior from conventional SGD, even when achieving comparable or lower training loss \citep{wilson2017marginal}. Beyond conventional gradient adaptation, trajectory-based methods incorporate information from historical parameter iterates through averaging, interpolation, or other update mechanisms. However, these approaches differ in their use of parameter history, aggregation strategies, and influence on subsequent updates. Thus, improved gradient adaptation or trajectory modification does not necessarily translate into consistent predictive performance across regression tasks, motivating further investigation of complementary parameter-update mechanisms.

\begin{figure}
  \centering
  \includegraphics[width=\columnwidth]{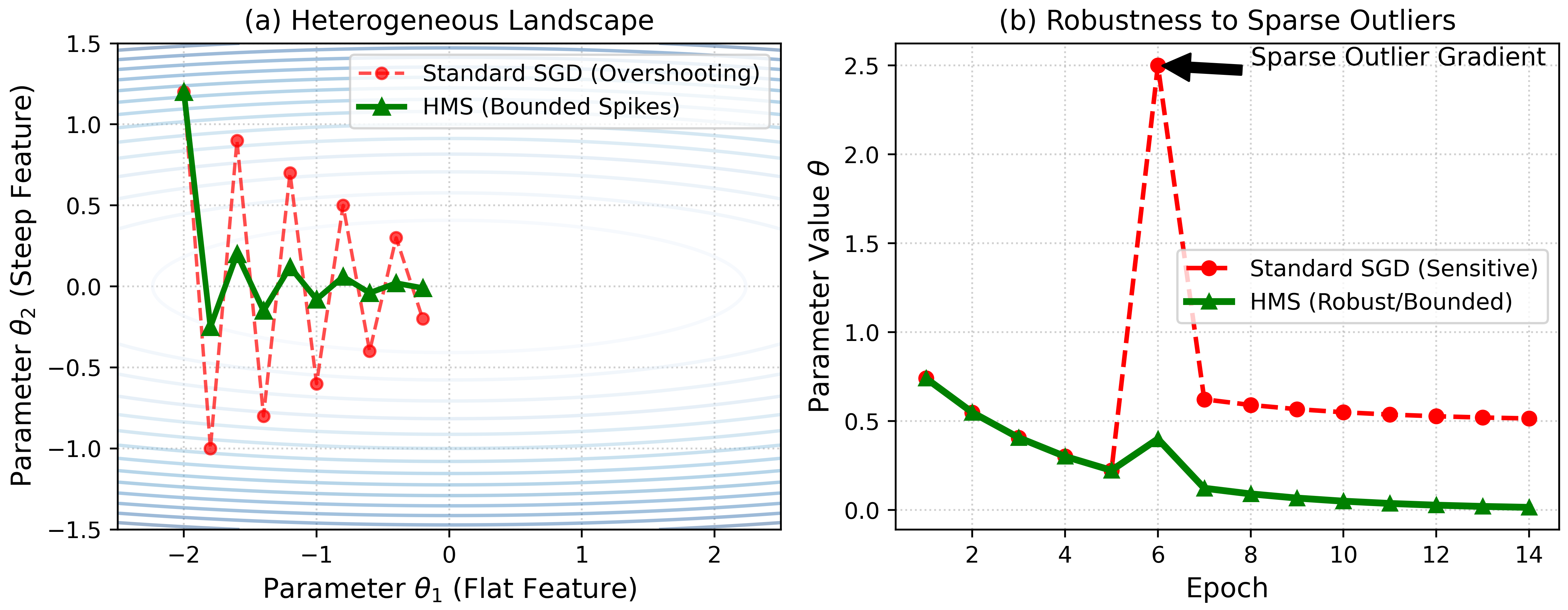}
  \caption{Conceptual illustration of possible parameter
trajectories with and without HMS: (a) parameter updates
in a heterogeneous optimization landscape and (b) responses
to an isolated large gradient perturbation. }
  \label{fig:1} 
  \vspace{-15pt}
\end{figure}

Motivated by these considerations, this paper proposes the Harmonic mean-based scalar (HMS), a lightweight, history-dependent parameter perturbation mechanism for SGD-family regression optimization. HMS operates on consecutive parameter iterates and is applied after the underlying optimizer update without modifying the loss function or gradient computation. For each parameter coordinate, a harmonic mean of consecutive parameters is used to construct a correction and incorporated into the candidate parameter update through a direction-dependent rule and a decaying scaling factor. Unlike methods that construct an averaged final estimator or maintain a separate slow-weight sequence, HMS directly modifies the parameter trajectory using information from consecutive iterates. The formulation introduces parameter-wise operations with linear computational complexity in the number of model parameters and can be incorporated into different SGD-family optimizers without altering their gradient-estimation procedures. Figure~\ref{fig:1} provides a schematic illustration of how HMS may modify parameter trajectories during optimization. Figure~\ref{fig:1}(a) depicts reduced oscillatory excursions relative to standard SGD in a heterogeneous optimization landscape, while Figure~\ref{fig:1}(b) illustrates a smaller parameter excursion following an isolated large gradient perturbation.  

The experimental evaluation investigates HMS across 13 SGD-family optimizers and 14 regression datasets using linear regression, multilayer perceptrons, long short-term memory networks, and gated recurrent units. Across 364 paired optimizer--dataset--model configurations, HMS achieves an average relative reduction in test mean squared error (MSE) of approximately 8\%, with substantially larger improvements observed in selected settings. Additional comparisons with Lookahead, SWA, EMA, and SPS methods assess the effectiveness of HMS relative to established trajectory-based and step-size adaptation approaches. Controlled ablations involving arithmetic-mean and generic perturbations investigate the contribution of the harmonic-mean formulation to the observed performance gains. Furthermore, hyperparameter sensitivity is examined to assess the practical implications of integrating HMS into different optimization frameworks. Collectively, these investigations characterize HMS as a lightweight, optimizer-compatible perturbation mechanism with the potential to improve regression performance while preserving the underlying gradient computations.  

The main contributions of this manuscript are summarized as follows:

\begin{itemize}[nosep]
    \item We propose HMS, a lightweight, history-dependent harmonic-mean perturbation mechanism that can be integrated into SGD-family optimizers without modifying their underlying gradient computations.
    \item We characterize the boundedness and asymptotic behavior of HMS-induced perturbations under explicit assumptions and establish a conditional stationarity result for HMS-enhanced SGD.
    \item We evaluate HMS across diverse regression datasets, SGD-family optimizers, and model architectures, with an extended comparison with trajectory-based methods and perturbation ablations.
\end{itemize} 

The remainder of this paper is organized as follows. Section~\ref{sec:related_work} reviews related work and  Section~\ref{sec:problem_setup} introduces formulation of regression problem, while Section~\ref{sec:hms} presents the proposed HMS mechanism and its integration with SGD-family optimizers. Sections~\ref{sec:theory} and~\ref{sec:optimization_dynamics} provide the theoretical analysis of HMS and examine its implications for optimization dynamics, respectively. Section~\ref{sec:experimental_setup} describes the experimental setup, and Section~\ref{sec:results} presents the results, comparative evaluations, and ablation studies. Finally, Section~\ref{sec:conclusion} concludes the article and outlines limitations and directions for future research.

\section{Related Work}
\label{sec:related_work}

This section examines optimization methods closely related to HMS, focusing on parameter averaging, trajectory-based updates, and perturbation mechanisms, with emphasis on their methodological and theoretical distinctions.

Parameter averaging and trajectory-based optimization methods have been investigated to improve statistical efficiency, convergence behavior, and generalization of stochastic optimization. Polyak--Ruppert averaging establishes favorable asymptotic properties by averaging SGD iterates, while weighted and suffix-averaging approaches extend this framework under different stochastic assumptions \citep{polyak1992averaging,luo2022sgdra,wei2025weighted}. SWA constructs an averaged parameter estimator from points along the optimization trajectory and has demonstrated improved generalization in deep neural networks \citep{izmailov2018averaging}. Subsequent theoretical investigations have related the benefits of parameter averaging to objective smoothing under specific assumptions \citep{nitanda2024parameter}. EMA recursively combines parameter estimates by assigning exponentially decreasing weights to earlier iterates, as employed in weight-averaged teacher models for semi-supervised learning \citep{tarvainen2017meanteacher}. Lookahead maintains fast and slow parameter sequences, periodically interpolating between them to modify the optimization trajectory \citep{zhang2019lookahead}. Similarly, SlowMo introduces slow-momentum updates across multiple local optimization steps in distributed training \citep{wang2020slowmo}. Although these methods incorporate historical parameter information, they differ in their update mechanisms, averaging rules, and auxiliary state requirements. In contrast, HMS constructs an elementwise correction from the regularized harmonic mean of the current and previous values of the parameters produced by the base optimizer. This correction is applied directly to the candidate update through a direction-dependent perturbation, without maintaining a separate averaged parameter sequence. 

Perturbation-based methods provide another approach to modifying optimization dynamics. Adaptive sharpness-aware minimization (ASAM) introduces scale-aware parameter perturbations to optimize a sharpness-aware objective \citep{kwon2021asam}. In a different setting, geometric perturbation strategies for differentially private SGD modify the direction and magnitude of gradient noise to improve optimization efficiency under privacy constraints \citep{duan2025geodp}. Unlike these approaches, HMS does not introduce an additional sharpness-aware objective or modify gradients to satisfy differential privacy. Instead, it applies a history-dependent correction to the candidate parameters generated by an existing optimizer. Convergence analyses of stochastic optimization methods further demonstrate the importance of assumptions on objective smoothness, stochastic gradients, and step-size selection. D\'efossez et al. \citep{defossez2022simple} established convergence bounds for Adam and AdaGrad under smoothness and bounded-gradient assumptions, while Mazumder et al. \citep{mazumder2023adamconstant} examined Adam with a constant step size in nonconvex optimization. Oikonomou and Loizou \citep{oikonomou2025sps} analyzed stochastic momentum methods employing Polyak-type step-size strategies and established convergence guarantees under specified conditions. These results emphasize that convergence guarantees depend on the optimizer update rule and the assumptions imposed on the objective and stochastic gradients. Accordingly, the theoretical analysis of HMS establishes bounds on the additional perturbation and characterizes its asymptotic behavior under explicit assumptions. 

\section{Regression Problem Formulation}
\label{sec:problem_setup}

Consider a supervised regression problem with input features $x \in \mathbb{R}^{p}$ and continuous targets $y \in \mathbb{R}$. Let $\mathcal{D}$ denote the underlying data distribution and $f(x;w)$ a parametric prediction model with parameters $w \in \mathbb{R}^{d}$. The objective is to minimize the expected regression risk
\begin{equation}
\label{eq:expected_risk}
\min_{w \in \mathbb{R}^{d}} F(w), \qquad F(w) = \mathbb{E}_{(x,y)\sim\mathcal{D}}\left[\ell(f(x;w),y)\right],
\end{equation}
where $\ell(\cdot,\cdot)$ denotes the loss function. For the regression tasks considered in this study, the squared-error loss is used, i.e., $\ell(\hat{y},y)=(\hat{y}-y)^2$. In stochastic optimization, the gradient of $F(w)$ is approximated using a sampled mini-batch $\xi_t$ of size $B$. At iteration $t$, the stochastic gradient is defined as
\begin{equation}
\label{eq:stochastic_gradient}
g_t = \frac{1}{B}\sum_{(x,y)\in\xi_t}\nabla_w\ell(f(x;w_t),y).
\end{equation}
For the theoretical analysis, the stochastic gradient is assumed to be conditionally unbiased with bounded variance:
\begin{equation}
\label{eq:gradient_assumptions}
\begin{aligned}
\mathbb{E}[g_t \mid \mathcal{F}_t] &= \nabla F(w_t), \quad
\mathbb{E}\left[\|g_t-\nabla F(w_t)\|_2^2 \mid \mathcal{F}_t\right] \leq \sigma^2,
\end{aligned}
\end{equation}
where $\mathcal{F}_t$ denotes the information available before sampling $\xi_t$, and $\sigma^2<\infty$ is a uniform bound on the conditional gradient variance. These assumptions are imposed for the theoretical analysis and need not hold for every sampling procedure. 

A general SGD-family optimizer produces a candidate parameter update of the form
\begin{equation}
\label{eq:base_optimizer}
\widetilde{w}_{t+1} = w_t-\eta_t\Phi_t(w_t,g_t,\mathcal{H}_t),
\end{equation}
where $\eta_t>0$ is the learning rate, $\mathcal{H}_t$ represents the optimizer's internal state, and $\Phi_t(\cdot)$ specifies its update transformation. This formulation accommodates conventional SGD, momentum-based methods, and adaptive optimizers, including Adam and its variants \citep{duchi2011adaptive,kingma2015adam,loshchilov2019adamw}. The proposed HMS mechanism acts on the candidate parameters $\widetilde{w}_{t+1}$ using information from the current parameter vector $w_t$ and the candidate parameter vector $\widetilde{w}_{t+1}$. The resulting update is expressed as
\begin{equation}
\label{eq:hms_general_update}
w_{t+1} = \widetilde{w}_{t+1}+\Delta_t^{\mathrm{HMS}},
\end{equation}
where $\Delta_t^{\mathrm{HMS}}\in\mathbb{R}^{d}$ denotes the history-dependent parameter perturbation. Its parameter-wise direction-dependent update rule is presented in Section~\ref{sec:hms}.

\section{Harmonic Mean-based Scalar (HMS)}
\label{sec:hms}

The harmonic mean gives relatively greater influence to smaller values when aggregating positive quantities. This characteristic motivates the proposed HMS, a lightweight, history-dependent parameter perturbation mechanism for SGD-family optimizers. Unlike conventional adaptive optimization methods that primarily modify gradient-based updates, HMS incorporates information from consecutive parameter iterates without altering the loss function, gradient computation, or internal update rule of the base optimizer. The resulting perturbation is controlled by a decaying scaling factor, allowing its contribution to decrease progressively during training.

\subsection{Harmonic-Mean Correction}

Let $w_t \in \mathbb{R}^d$ denote the parameter vector at iteration $t$, and let $\widetilde{w}_{t+1}$ represent the candidate parameter vector obtained from the base optimizer, as defined in \eqref{eq:base_optimizer}. For each parameter coordinate $i$, the magnitudes of the current and candidate parameter values are defined as
\begin{equation}
a_{t,i}=|w_{t,i}|, \qquad
b_{t,i}=|\widetilde{w}_{t+1,i}|.
\label{eq:hms_magnitudes}
\end{equation}
\noindent
HMS computes their regularized harmonic mean as
\begin{equation}
h_{t,i}=
\frac{2a_{t,i}b_{t,i}}
{a_{t,i}+b_{t,i}+\varepsilon},
\qquad \varepsilon>0,
\label{eq:hms_harmonic_mean}
\end{equation}
where $\varepsilon$ is a numerical constant that prevents division by zero. The correction is then obtained by subtracting the smaller parameter magnitude:
\begin{equation}
c_{t,i}=h_{t,i}-\min(a_{t,i},b_{t,i}).
\label{eq:hms_correction}
\end{equation}
\noindent
Defining
$m_{t,i}=\min(a_{t,i},b_{t,i})$ and
$M_{t,i}=\max(a_{t,i},b_{t,i})$,
the correction can be expressed as
\begin{equation}
c_{t,i}=
\frac{
m_{t,i}(M_{t,i}-m_{t,i}-\varepsilon)
}{
M_{t,i}+m_{t,i}+\varepsilon
}.
\label{eq:hms_correction_expanded}
\end{equation}

\noindent
Since $m_{t,i},M_{t,i}\geq 0$ and $\varepsilon>0$, the correction satisfies
\begin{equation}
|c_{t,i}|
\leq \min(a_{t,i},b_{t,i}).
\label{eq:hms_correction_bound}
\end{equation}
\noindent
When $a_{t,i}=b_{t,i}=m_{t,i}>0$, the correction becomes
\begin{equation}
c_{t,i}=
-\frac{m_{t,i}\varepsilon}
{2m_{t,i}+\varepsilon}.
\label{eq:hms_equal_magnitude}
\end{equation} 

\subsection{Direction-Dependent Parameter Update}

The HMS correction is incorporated into the candidate update according to the relative change in each parameter coordinate. The sign of $c_{t,i}$ depends on the difference between the two parameter magnitudes, which is defined as

\begin{equation}
s_{t,i}=
\begin{cases}
+1, & \widetilde{w}_{t+1,i} > w_{t,i},\\
0, & \widetilde{w}_{t+1,i} = w_{t,i},\\
-1, & \widetilde{w}_{t+1,i} < w_{t,i}.
\end{cases}
\label{eq:hms_direction}
\end{equation}
\noindent
When \(\tilde{w}_{t+1,i}=w_{t,i}\), the direction indicator is zero, and the corresponding HMS perturbation vanishes. This prevents the correction from introducing an artificial parameter displacement when the candidate and current parameter values coincide. Table~\ref{tab:hms_numeric} illustrates the direction-dependent correction for representative parameter transitions between the current and candidate parameter values. The numerical values are computed using $\varepsilon=0.1$, while $r_t$ denotes the perturbation scale. The parameter update is given by
\begin{equation}
w_{t+1,i}=
\widetilde{w}_{t+1,i}
+r_t s_{t,i}c_{t,i},
\label{eq:hms_update}
\end{equation}
where $r_t\geq 0$ controls the magnitude of the additional perturbation. Accordingly, the HMS perturbation is
\begin{equation}
\Delta_{t,i}^{\mathrm{HMS}}
=r_t s_{t,i}c_{t,i}.
\label{eq:hms_perturbation}
\end{equation}
\noindent
Combining \eqref{eq:hms_correction_bound} and \eqref{eq:hms_perturbation} yields
\begin{equation}
|\Delta_{t,i}^{\mathrm{HMS}}|
\leq r_t\min(a_{t,i},b_{t,i}).
\label{eq:hms_perturbation_bound}
\end{equation}

\noindent
The HMS correction modifies the coordinate-wise displacement generated by the base optimizer. Defining
$d_{t,i}=\widetilde{w}_{t+1,i}-w_{t,i}$, the corrected
displacement can be expressed as
\begin{equation}
w_{t+1,i}-w_{t,i}
=
s_{t,i}\left(|d_{t,i}|+r_tc_{t,i}\right).
\label{eq:hms_displacement}
\end{equation}
For a nonzero candidate displacement, a positive correction
amplifies the displacement in its original direction,
while a negative correction may attenuate, cancel, or
reverse it, depending on its scaled magnitude. 

\begin{table}[t]
\caption{Illustrative HMS parameter updates for
$\varepsilon=0.1$.}
\label{tab:hms_numeric}
\centering
\footnotesize
\begin{tabular}{ccccc}
\toprule
$w_{t,i}$ &
$\widetilde{w}_{t+1,i}$ &
$s_{t,i}$ &
$c_{t,i}$ &
$w_{t+1,i}$ \\
\midrule
$-2$ & $1$  & $+1$ & $0.2903$ & $1+0.2903r_t$ \\
$1$  & $2$  & $+1$ & $0.2903$ & $2+0.2903r_t$ \\
$-2$ & $-1$ & $+1$ & $0.2903$ & $-1+0.2903r_t$ \\
$2$  & $1$  & $-1$ & $0.2903$ & $1-0.2903r_t$ \\
$1$  & $-2$ & $-1$ & $0.2903$ & $-2-0.2903r_t$ \\
$-1$ & $-2$ & $-1$ & $0.2903$ & $-2-0.2903r_t$ \\
$1$  & $1$  & $0$  & $-0.0476$ & $1$ \\
$-1$ & $1$  & $+1$ & $-0.0476$ & $1-0.0476r_t$ \\
$1$  & $1.05$ & $+1$ & $-0.0233$ & $1.05-0.0233r_t$ \\
$0$  & $1$  & $+1$ & $0$ & $1$ \\
\bottomrule
\end{tabular}
\end{table}

\subsection{Perturbation Scaling and Decay} 

The HMS correction is applied at every mini-batch iteration, while the perturbation scale is decayed periodically at the epoch level. Let $e(t)$ denote the number of completed training epochs before iteration $t$. Given an initial perturbation scale $r_0>0$, decay factor $\rho\in(0,1)$, and decay interval $n\geq1$, the perturbation scale is defined as
\begin{equation}
r_t=r_0\rho^{\lfloor e(t)/n\rfloor}.
\label{eq:hms_decay}
\end{equation}
The scale remains constant within each decay interval and is multiplied by $\rho$ after every $n$ completed epochs. This schedule controls the persistence of the HMS perturbation. Under bounded parameter iterates, such that $\|w_t\|_2\leq R$ for some finite $R$, the perturbation
bound becomes
\begin{equation}
\|\Delta_t^{\mathrm{HMS}}\|_2
\leq Rr_0\rho^{\lfloor e(t)/n\rfloor}.
\end{equation}
\noindent
As training progresses indefinitely, $e(t)\to\infty$.
Since $\rho\in(0,1)$, the HMS perturbation satisfies
\begin{equation}
\lim_{t\to\infty}
\|\Delta_t^{\mathrm{HMS}}\|_2=0.
\label{eq:hms_vanishing}
\end{equation}
Consequently, the contribution of HMS to each candidate parameter update diminishes asymptotically, while the underlying optimizer continues its update process. Algorithm~\ref{alg:hms} summarizes the integration of HMS with an SGD-family optimizer.  

\begin{algorithm}[t]
\caption{HMS-enhanced SGD-family optimization}
\label{alg:hms}
\begin{algorithmic}[1]
\STATE \textbf{Input:} Base optimizer, initial weights $w_0$, initial scale $r_0>0$, decay factor $\rho\in(0,1)$, decay interval $n\geq1$, and $\varepsilon>0$
\STATE Initialize optimizer state $\mathcal{H}_0$ and $t\leftarrow0$
\FOR{each epoch $e=0,1,\ldots$}
    \STATE $r_t\leftarrow r_0\rho^{\lfloor e/n\rfloor}$
    \FOR{each mini-batch $\xi_t$}
        \STATE Compute stochastic gradient $g_t$
        \STATE Compute candidate parameters $\widetilde{w}_{t+1}$ and update the optimizer state $\mathcal{H}_{t+1}$ using the base optimizer
        \FOR{each coordinate $i=1,\ldots,d$}
            \STATE $a\leftarrow |w_{t,i}|$ and $b\leftarrow |\widetilde{w}_{t+1,i}|$
            \STATE $h\leftarrow 2ab/(a+b+\varepsilon)$
            \STATE $c_{t,i}\leftarrow h-\min(a,b)$
            \IF{$\widetilde{w}_{t+1,i} > w_{t,i}$}
                \STATE $s_{t,i}\leftarrow +1$
            \ELSIF{$\widetilde{w}_{t+1,i} < w_{t,i}$}
                \STATE $s_{t,i}\leftarrow -1$
            \ELSE
                \STATE $s_{t,i}\leftarrow 0$
            \ENDIF
            \STATE $w_{t+1,i}\leftarrow \widetilde{w}_{t+1,i}+r_t s_{t,i}c_{t,i}$
        \ENDFOR
        \STATE $t\leftarrow t+1$
    \ENDFOR
\ENDFOR
\end{algorithmic}
\end{algorithm}  

 \subsection{Computational Complexity}
Computing the harmonic mean $h_{t,i}$, correction $c_{t,i}$, and perturbation $\Delta_{t,i}^{\mathrm{HMS}}$ requires a constant number of arithmetic and comparison operations per coordinate, resulting in $O(d)$ additional computational work per iteration for a model with $d$ parameters. These operations can be vectorized for parallel execution, although the practical runtime overhead depends on the model architecture and hardware implementation. HMS requires access to the current parameters $w_t$ and candidate parameters $\widetilde{w}_{t+1}$, introducing at most $O(d)$ memory. Thus, HMS adds linear computational and memory overhead while preserving underlying gradient computations.

\section{Theoretical Analysis}
\label{sec:theory}
This section characterizes the magnitude and asymptotic behavior of the HMS perturbation defined in Section~\ref{sec:hms}. The analysis first establishes properties that hold for any base optimizer producing $\widetilde{w}_{t+1}$. A subsequent result provides a conditional stationarity guarantee for HMS-enhanced SGD.  

\subsection{Assumptions and Notation}

Let $F:\mathbb{R}^d\rightarrow\mathbb{R}$ denote the expected regression risk in \eqref{eq:expected_risk}. The baseline update produces $\widetilde{w}_{t+1}$ according to \eqref{eq:base_optimizer}, and HMS produces $w_{t+1}=\widetilde{w}_{t+1}+\Delta_t^{\mathrm{HMS}}$ as in \eqref{eq:hms_general_update}. For the stochastic SGD, the following conditions are imposed.  \\[4pt]
\noindent\textbf{A1 (Smoothness and lower boundedness):} $F$ is differentiable, bounded below by $F_{\inf}>-\infty$, and has an $L$-Lipschitz continuous gradient for some $L>0$:
\begin{equation}
\|\nabla F(u)-\nabla F(v)\|_2\leq L\|u-v\|_2.
\label{eq:theory_smoothness}
\end{equation}
\noindent\textbf{A2 (Stochastic gradients):} With $\mathcal{F}_t$ denoting the history before the mini-batch is drawn, the gradient estimator satisfies
\begin{equation}
\begin{aligned}
\mathbb{E}[g_t\mid\mathcal{F}_t]&=\nabla F(w_t), \mathbb{E}[\|g_t-\nabla F(w_t)\|_2^2\mid\mathcal{F}_t]&\leq\sigma^2.
\end{aligned}
\label{eq:theory_gradient_conditions}
\end{equation}
\noindent\textbf{A3 (Bounded iterates):} There exists $R<\infty$ such that $\|w_t\|_2\leq R$ and $\|\widetilde{w}_{t+1}\|_2\leq R$ for all $t$. Consequently, A1 implies the existence of $G<\infty$ satisfying $\|\nabla F(\widetilde{w}_{t+1})\|_2\leq G$. \\[4pt]
\noindent\textbf{A4 (Perturbation schedule):} The parameter perturbation scale follows an epoch-based geometric
decay schedule, $r_t=r_0\rho^{\lfloor e(t)/n\rfloor}$, where $r_0>0$, $\rho\in(0,1)$, $n\geq1$ is the decay
interval in epochs, and $e(t)$ denotes the number of
completed epochs before iteration $t$. Each epoch
contains at least one and at most $K<\infty$
mini-batch iterations. \\[4pt]
\noindent
Assumptions A1–A4 are sufficient but are not asserted to hold automatically for every model or SGD-family optimizer. In particular, A3 is an additional bounded-trajectory assumption rather than a consequence of the HMS update.

\subsection{Correction and Perturbation Bounds}
\vspace{4pt}
\noindent\textbf{Lemma 1 (Bound on the regularized correction):} Let $a,b\geq0$ and $\varepsilon>0$. Define
\begin{equation}
h=\frac{2ab}{a+b+\varepsilon},\qquad c=h-\min(a,b).
\label{eq:theory_scalar_def}
\end{equation}
\begin{equation}
-\min(a,b)\leq c\leq\min(a,b), \quad \text{hence}, |c|\leq\min(a,b).
\label{eq:theory_scalar_bound}
\end{equation}
\noindent\emph{Proof:} Put $m=\min(a,b)$ and $M=\max(a,b)$. Direct simplification yields
\begin{equation}
c=\frac{m(M-m-\varepsilon)}{M+m+\varepsilon}.
\label{eq:theory_scalar_expansion}
\end{equation}
Since $|M-m-\varepsilon|\leq M+m+\varepsilon$, it follows that $|c|\leq m$. This also covers $a=b=0$, for which $c=0$. For $\varepsilon>0$, the correction need not be nonnegative. In particular, when $a=b>0$, $c=-a\varepsilon/(2a+\varepsilon)<0$. Thus, the nonnegative-correction bound derived for an unregularized harmonic mean does not apply to the algorithm analyzed here.  \\[4pt]
\noindent\textbf{Lemma 2 (Bound on the HMS update):} For the coordinate-wise perturbation in \eqref{eq:hms_perturbation},
\begin{equation}
|\Delta_{t,i}^{\mathrm{HMS}}|\leq r_t\min\bigl(|w_{t,i}|,|\widetilde{w}_{t+1,i}|\bigr),
\label{eq:theory_coordinate_bound}
\end{equation}
and consequently
\begin{equation}
\|\Delta_t^{\mathrm{HMS}}\|_2\leq r_t\|w_t\|_2.
\label{eq:theory_vector_bound}
\end{equation}
Under A3, $\|\Delta_t^{\mathrm{HMS}}\|_2\leq Rr_t$.  \\[4pt]
\noindent\emph{Proof:} The direction indicator in \eqref{eq:hms_direction} satisfies ($\lvert s_{t,i}\rvert \leq 1$). Applying Lemma 1 to each coordinate establishes \eqref{eq:theory_coordinate_bound}. Squaring the coordinate bounds and summing gives
$\|\Delta_t^{\mathrm{HMS}}\|_2^2\leq r_t^2\sum_i|w_{t,i}|^2$, establishing \eqref{eq:theory_vector_bound}. The bound controls the additional perturbation, not the magnitude or descent direction of the complete update. The sign of the regularized correction determines whether the displacement proposed by the base optimizer is amplified or attenuated in a given coordinate.

\subsection{Asymptotic Effect of the Decay Schedule}
\vspace{4pt}
\noindent\textbf{Lemma 3 (Vanishing and summability):} Under A3--A4, the HMS perturbation satisfies
\begin{equation}
\lim_{t\to\infty}
\|\Delta_t^{\mathrm{HMS}}\|_2=0,
\qquad
\sum_{t=0}^{\infty}
\|\Delta_t^{\mathrm{HMS}}\|_2<\infty.
\label{eq:theory_summability}
\end{equation}
\noindent\emph{Proof:} By Lemma 2 and A3, $\|\Delta_t^{\mathrm{HMS}}\|_2\leq Rr_t$.

Since each epoch contains at most $K$ mini-batch iterations and the perturbation scale is constant over every $n$ epochs, each decay interval contains at most $nK$ iterations. Therefore,
\begin{equation} 
\sum_{t=0}^{\infty}r_t
\leq nKr_0\sum_{k=0}^{\infty}\rho^k=\frac{nKr_0}{1-\rho}<\infty. 
\label{eq:theory_r_sum}
\end{equation}
\noindent
Consequently,
\begin{equation}
\sum_{t=0}^{\infty}
\|\Delta_t^{\mathrm{HMS}}\|_2
\leq
\frac{RnKr_0}{1-\rho}<\infty.
\end{equation}
\noindent
Since a summable sequence of nonnegative terms
converges to zero,
\begin{equation}
\lim_{t\to\infty}
\|\Delta_t^{\mathrm{HMS}}\|_2=0.
\end{equation} 

\subsection{Conditional Stationarity Result for SGD}

A convergence statement for an arbitrary optimizer transformation $\Phi_t$ cannot be deduced solely from Lemmas 1--3. The following result therefore considers plain SGD, for which the candidate update is $\widetilde{w}_{t+1}=w_t-\eta_tg_t$. We assume that the initial parameter vector $w_0$ is deterministic and that the learning rates follow a deterministic sequence. \\[4 pt]
\noindent\textbf{Theorem 1 (Weighted-average stationarity of HMS-enhan-ced SGD):} Suppose A1--A4 hold and the learning rates form a deterministic sequence satisfying $0<\eta_t\leq1/L$. Let $S_T=\sum_{t=0}^{T-1}\eta_t$. Then

{\footnotesize
\begin{equation}
\begin{aligned}
&\frac{1}{S_T}\sum_{t=0}^{T-1}\eta_t
\mathbb{E}\bigl[\|\nabla F(w_t)\|_2^2\bigr] \leq \\
&\frac{2\bigl(F(w_0)-F_{\inf}\bigr)
+L\sigma^2\sum_{t<T}\eta_t^2
+2GR\sum_{t<T}r_t
+LR^2\sum_{t<T}r_t^2}{S_T}.
\end{aligned}
\label{eq:theory_stationarity_bound}
\end{equation}}
\noindent
If additionally $\sum_t\eta_t=\infty$ and $\sum_t\eta_t^2<\infty$, the left-hand side of \eqref{eq:theory_stationarity_bound} converges to zero as $T\to\infty$. \\[4 pt]
\noindent\emph{Proof:} By $L$-smoothness, unbiasedness, and the conditional variance bound,
{\footnotesize \begin{equation}
\begin{aligned}
\mathbb{E}[F(\widetilde{w}_{t+1})\mid\mathcal{F}_t]
&\leq F(w_t)-\eta_t\|\nabla F(w_t)\|_2^2+\frac{L\eta_t^2}{2}
\bigl(\|\nabla F(w_t)\|_2^2+\sigma^2\bigr)\\
&\leq F(w_t)-\frac{\eta_t}{2}
\|\nabla F(w_t)\|_2^2
+\frac{L\eta_t^2\sigma^2}{2},
\end{aligned}
\label{eq:theory_base_descent}
\end{equation}}
\noindent
where the last inequality uses $\eta_t\leq1/L$. Applying the smoothness inequality again at $\widetilde{w}_{t+1}$ and using Lemma 2 together with A3 gives
\begin{equation}
F(w_{t+1})\leq F(\widetilde{w}_{t+1})
+GRr_t+\frac{LR^2r_t^2}{2}.
\label{eq:theory_perturbed_descent}
\end{equation}
Taking expectations, summing over $t=0,\ldots,T-1$, using $\mathbb{E}[F(w_T)]\geq F_{\inf}$, and rearranging yields \eqref{eq:theory_stationarity_bound}. Under the additional step-size conditions, $S_T\to\infty$, whereas $\sum_t\eta_t^2$, $\sum_t r_t$, and $\sum_t r_t^2$ are finite. So, the upper bound tends to zero. Thus, Theorem 1 establishes that the HMS perturbation preserves weighted-average asymptotic stationarity of SGD under the stated smoothness, bounded-trajectory, and diminishing-step-size assumptions. Together with the perturbation bounds and decay analysis, this result provides a theoretical basis for incorporating the proposed history-dependent correction without violating the established stationarity conditions. 

\subsection{Role of Perturbation Scale and Mini-Batch Size}

The scale $r_t$ determines the magnitude of the HMS correction independently of the base optimizer's learning rate. By Lemma 2, increasing $r_t$ enlarges the maximum admissible perturbation, but does not guarantee faster progress toward a stationary point. Conversely, a smaller scale limits the perturbation's influence. The mini-batch size $B$ affects the stochastic-gradient estimator, but not the algebraic HMS correction. If the per-sample gradient estimates are conditionally independent given $\mathcal{F}_t$ and have conditional variance bounded by $\sigma_{\mathrm{sample}}^2$, the mini-batch gradient satisfies

\begin{equation}
\mathbb{E}\left[\|g_t-\nabla F(w_t)\|_2^2\mid\mathcal{F}_t\right]\leq\frac{\sigma_{\mathrm{sample}}^2}{B}.
\end{equation}
This relation can improve the stochastic term in \eqref{eq:theory_stationarity_bound}; however, the perturbation terms remain and the relation does not establish monotonic improvements in wall-clock convergence or test MSE as $B$ increases. Correlated sampling, nonuniform batches, and data heterogeneity may also invalidate the simple inverse-batch-size variance scaling. Claims of reduced oscillation, faster convergence, or improved generalization are demonstrated through experimental results.

\section{Implications for Optimization Dynamics}
\label{sec:optimization_dynamics}

This section examines how the HMS perturbation affects the update magnitude and convergence properties of stochastic optimization. The analysis first quantifies the deviation introduced by HMS relative to the base optimizer. A conditional stationarity result is then derived for HMS-enhanced SGD under standard stochastic-gradient assumptions and additional restrictions on the perturbation sequence.

\subsection{Bounded Trajectory Perturbation}

HMS modifies the candidate update of the base optimizer through a history-dependent perturbation. Although this correction changes the optimization trajectory, its magnitude is explicitly controlled by the scaling factor $r_t$. The following lemma bounds the resulting change in step length. \\[5 pt]
\textbf{Lemma 4 (Bounded step deviation):} Let $\widetilde{w}_{t+1}$ denote the candidate update produced by the base optimizer and $w_{t+1}$ the HMS-corrected update \eqref{eq:hms_update}. Then, for every iteration $t$,
\begin{equation}
\begin{aligned} 
\|w_{t+1}-w_t\|_2
&\leq
\|\widetilde{w}_{t+1}-w_t\|_2
+\|\Delta_t^{\mathrm{HMS}}\|_2\\
&\leq
\|\widetilde{w}_{t+1}-w_t\|_2
+r_t\|w_t\|_2.
\end{aligned}
\label{eq:hms_step_bound}
\end{equation}
\noindent
\textit{Proof:}
From the HMS update in \eqref{eq:hms_general_update},
\begin{equation}
w_{t+1}-w_t
=
(\widetilde{w}_{t+1}-w_t)
+\Delta_t^{\mathrm{HMS}}.
\end{equation}
Applying the triangle inequality yields
\begin{equation}
\begin{aligned}
\|w_{t+1}-w_t\|_2
\leq&
\|\widetilde{w}_{t+1}-w_t\|_2+\|\Delta_t^{\mathrm{HMS}}\|_2.
\end{aligned}
\label{eq:hms_triangle}
\end{equation}
\noindent
From \eqref{eq:hms_perturbation_bound},
\begin{equation}
|\Delta_{t,i}^{\mathrm{HMS}}|
\leq
r_t\min\left(
|w_{t,i}|,
|\widetilde{w}_{t+1,i}|
\right)
\leq r_t|w_{t,i}|.
\end{equation}
Summing the squared coordinate-wise bounds gives

\begin{equation}
\|\Delta_t^{\mathrm{HMS}}\|_2^2
\leq r_t^2\|w_t\|_2^2.
\label{eq:hms_norm_bound}
\end{equation}
Substituting it into \eqref{eq:hms_triangle} completes the proof. Lemma 2 establishes that the HMS-corrected step differs from the candidate step by at most $r_t\|w_t\|_2$. Thus, HMS update is bounded whenever parameter norm and perturbation scale are bounded.  

\subsection{Compatibility with Nonconvex Convergence}
Theorem 1 establishes a conditional stationarity guarantee for HMS-enhanced SGD under bounded-trajectory and perturbation-decay assumptions. We now provide a complementary analysis that directly characterizes the perturbation magnitude relative to the learning-rate sequence. The analysis establishes weighted-average stationarity under a summability condition on the squared HMS perturbations. This distinction identifies an alternative sufficient condition for preserving asymptotic stationarity in stochastic optimization. \\[3 pt]  
\textbf{Theorem 2 (Conditional stationarity of HMS-enhanced SGD):} Let $F:\mathbb{R}^{d}\rightarrow\mathbb{R}$ be $L$-smooth and bounded below by $F_{\inf}>-\infty$, where $L>0$, and suppose $\mathbb{E}[F(w_0)]<\infty$. Consider the HMS-enhanced SGD iteration

\begin{equation}
w_{t+1}
=
w_t-\eta_tg_t+\Delta_t^{\mathrm{HMS}},
\label{eq:hms_sgd_iteration}
\end{equation}
where, the stochastic gradients satisfy
\begin{equation}
\begin{aligned}
\mathbb{E}[g_t\mid\mathcal{F}_t] &= \nabla F(w_t), \mathbb{E}\left[\|g_t-\nabla F(w_t)\|_2^2\mid\mathcal{F}_t\right] \leq \sigma^2.
\end{aligned}
\label{eq:hms_sgd_assumptions}
\end{equation}
\noindent
Suppose $\eta_t$ form a deterministic sequence satisfying
\begin{equation}
0<\eta_t\leq\frac{1}{4L},
\qquad
\sum_{t=0}^{\infty}\eta_t=\infty,
\qquad
\sum_{t=0}^{\infty}\eta_t^2<\infty,
\label{eq:hms_lr_conditions}
\end{equation}
and the perturbation sequence satisfies
\begin{equation}
\sum_{t=0}^{\infty}
\frac{
\mathbb{E}\|\Delta_t^{\mathrm{HMS}}\|_2^2
}{\eta_t}
<\infty.
\label{eq:hms_summability}
\end{equation}
\noindent
Then, for every $T\geq1$,
{\footnotesize
\begin{equation}
\begin{aligned} 
&\frac{
\sum_{t=0}^{T-1}
\eta_t\,
\mathbb{E}\|\nabla F(w_t)\|_2^2
}{
\sum_{t=0}^{T-1}\eta_t
} \leq \frac{
2\left(\mathbb{E}[F(w_0)]-F_{\inf}\right)
}{
\sum_{t=0}^{T-1}\eta_t
}
+
\frac{
2L\sigma^2\sum_{t=0}^{T-1}\eta_t^2
}{
\sum_{t=0}^{T-1}\eta_t
}
+R_T,
\end{aligned}
\label{eq:hms_stationarity_bound}
\end{equation}
} 
\begin{equation}
R_T=
\frac{
2\sum_{t=0}^{T-1}
\left(\eta_t^{-1}+L\right)
\mathbb{E}\|\Delta_t^{\mathrm{HMS}}\|_2^2
}{
\sum_{t=0}^{T-1}\eta_t
}.
\label{eq:hms_remainder}
\end{equation}
\noindent
Consequently,
\begin{equation}
\lim_{T\rightarrow\infty}
\frac{
\sum_{t=0}^{T-1}
\eta_t\,
\mathbb{E}\|\nabla F(w_t)\|_2^2
}{
\sum_{t=0}^{T-1}\eta_t
}
=0.
\label{eq:hms_stationarity_limit}
\end{equation}
\noindent
\textit{Proof:}
By $L$-smoothness,
\begin{equation}
\begin{aligned}
F(w_{t+1})
\leq&
F(w_t)
+\langle\nabla F(w_t),u_t\rangle +\frac{L}{2}\|u_t\|_2^2,
\end{aligned}
\label{eq:hms_descent}
\end{equation}
where $u_t=-\eta_tg_t+\Delta_t^{\mathrm{HMS}}$. Using
$\|a+b\|_2^2\leq
2\|a\|_2^2+2\|b\|_2^2$,
we obtain
\begin{equation}
\begin{aligned}
&F(w_{t+1})
\leq
F(w_t)
-\eta_t\langle\nabla F(w_t),g_t\rangle \\
&+\langle\nabla F(w_t), \Delta_t^{\mathrm{HMS}}\rangle+L\eta_t^2\|g_t\|_2^2
+L\|\Delta_t^{\mathrm{HMS}}\|_2^2.
\end{aligned}
\label{eq:hms_descent_expanded}
\end{equation}
\noindent
Taking expectations and applying the unbiased-gradient and bounded-variance assumptions yields
\begin{equation}
\begin{aligned}
& \mathbb{E}[F(w_{t+1})]
\leq
\mathbb{E}[F(w_t)]-(\eta_t-L\eta_t^2)
\mathbb{E}\|\nabla F(w_t)\|_2^2\\
&+L\eta_t^2\sigma^2+\mathbb{E}\langle\nabla F(w_t),
\Delta_t^{\mathrm{HMS}}\rangle+L\mathbb{E}
\|\Delta_t^{\mathrm{HMS}}\|_2^2.
\end{aligned}
\label{eq:hms_expected_descent}
\end{equation}
\noindent
By Young's inequality,
\begin{equation}
\begin{aligned}
\langle\nabla F(w_t),
\Delta_t^{\mathrm{HMS}}\rangle
\leq&
\frac{\eta_t}{4}
\|\nabla F(w_t)\|_2^2+\frac{1}{\eta_t}
\|\Delta_t^{\mathrm{HMS}}\|_2^2.
\end{aligned}
\label{eq:hms_young}
\end{equation}
\noindent
Substituting \eqref{eq:hms_young} into
\eqref{eq:hms_expected_descent} gives
{\footnotesize
\begin{equation}
\begin{aligned}
\left(\frac{3\eta_t}{4}
-L\eta_t^2\right)
&\mathbb{E}\|\nabla F(w_t)\|_2^2
\leq
\mathbb{E}[F(w_t)-F(w_{t+1})]+\\L\eta_t^2\sigma^2
& +\left(\frac{1}{\eta_t}+L\right)
\mathbb{E}\|\Delta_t^{\mathrm{HMS}}\|_2^2.
\end{aligned}
\label{eq:hms_intermediate_bound} 
\end{equation}}
\noindent
Since $\eta_t\leq1/(4L)$, $ \frac{3\eta_t}{4}-L\eta_t^2\geq\frac{\eta_t}{2}$. Therefore,
{\footnotesize
\begin{equation}
\begin{aligned}
\frac{\eta_t}{2}
\mathbb{E}\|\nabla F(w_t)\|_2^2
\leq \mathbb{E}[F(w_t)-F(w_{t+1})]+L\eta_t^2\sigma^2 +\left(\frac{1}{\eta_t}+L\right)
\mathbb{E}\|\Delta_t^{\mathrm{HMS}}\|_2^2.
\end{aligned}
\label{eq:hms_one_step_result}
\end{equation}}
\noindent
Summing \eqref{eq:hms_one_step_result} over
$t=0,\ldots,T-1$, applying the telescoping sum, and using $\mathbb{E}[F(w_T)]\geq F_{\inf}$ yields \eqref{eq:hms_stationarity_bound}. Finally, conditions \eqref{eq:hms_lr_conditions}
and \eqref{eq:hms_summability} imply
\begin{equation}
\frac{
\sum_{t=0}^{T-1}\eta_t^2
}{
\sum_{t=0}^{T-1}\eta_t
}\rightarrow0,
\qquad
R_T\rightarrow0.
\end{equation}
Taking $T\rightarrow\infty$ in
\eqref{eq:hms_stationarity_bound} establishes
\eqref{eq:hms_stationarity_limit}. 

\subsection{Implications of Perturbation Decay}

Theorem 2 requires the HMS perturbation to be controlled relative to the learning-rate sequence. The geometric decay schedule in \eqref{eq:hms_decay} provides a mechanism for satisfying this requirement, but convergence of $r_t$ to zero alone is insufficient. In particular, if the HMS-corrected iterates satisfy $\|w_t\|_2\leq W$ for some finite $W$, then \eqref{eq:hms_norm_bound} gives $\mathbb{E}\|\Delta_t^{\mathrm{HMS}}\|_2^2 \leq W^2r_t^2$. Consequently, the perturbation summability condition in \eqref{eq:hms_summability} is satisfied whenever $\sum_{t=0}^{\infty} \frac{r_t^2}{\eta_t}<\infty$. A sufficient condition for perturbation summability
is obtained when the perturbation scale follows
the epoch-based geometric decay schedule in
\eqref{eq:hms_decay} and the learning rate decreases
polynomially as
\begin{equation}
\eta_t=\eta_0(t+1)^{-\alpha},
\qquad
1/2<\alpha\leq1,
\end{equation}
where, $0<\eta_0\leq1/(4L)$. Since each epoch contains at most $K$ iterations, the $k$-th decay interval contains at most $nK$ iterations, with $t+1\leq(k+1)nK$. Therefore,
\begin{equation}
\begin{aligned}
\sum_{t=0}^{\infty}\frac{r_t^2}{\eta_t}
\leq
\frac{nKr_0^2}{\eta_0}
\sum_{k=0}^{\infty}
\rho^{2k}\big((k+1)nK\big)^\alpha<\infty.
\end{aligned}
\label{eq:hms_geometric_polynomial}
\end{equation}
\noindent
The series converges as geometric decay
dominates polynomial growth. Under bounded
parameter iterates, it follows that
\begin{equation}
\sum_{t=0}^{\infty}
\frac{
\mathbb{E}\|\Delta_t^{\mathrm{HMS}}\|_2^2
}{\eta_t}
<\infty.
\end{equation}
\noindent
Thus, the epoch-based perturbation schedule satisfies the weighted summability condition required for the asymptotic stationarity guaranty in Theorem 2.

\section{Experimental Setup}
\label{sec:experimental_setup}

\subsection{Benchmark Datasets and Models}
We evaluated HMS on 14 regression datasets, comprising 13 tabular regression benchmarks and one sequential regression benchmark. The tabular datasets include Boston Housing, Diabetes, Concrete Compressive Strength, Fuel Efficiency, CT Slices, California Housing, Kin8nm,
Naval Propulsion, Protein Structure, Bike Sharing, Wine Quality, Appliances Energy, and Combined Cycle Power Plant. Linear regression (LR) and multilayer perceptron (MLP) models were evaluated on the 13 tabular datasets, while long short-term memory (LSTM) and gated recurrent unit (GRU) models were evaluated on the Yahoo Stock forecasting dataset. The MLP employed two hidden layers with 64 to 128 units and ReLU activations. All models were optimized using the mean squared error (MSE) objective. In summary, the evaluation comprised 338 tabular configurations ($13$ datasets $\times$ $2$ models (LR, MLP) $\times$ $13$ optimizers) and 26 recurrent configurations ($1$ dataset $\times$ $2$ models (LSTM, GRU) $\times$ $13$ optimizers), yielding 364 baseline configurations and their corresponding HMS-enhanced counterparts.

\subsection{Baseline Optimizers and Evaluation Protocol}
HMS was integrated with 13 optimization methods, such as SGD, Momentum, NAG, AdaGrad, RMSprop, AdaDelta, Adam, AdaMax, NAdam, AdamW, RAdam, ASGD, and Rprop. Each baseline optimizer was compared with its HMS-enhanced counterpart using the same dataset, model architecture, and training configuration. The HMS-specific hyperparameters were set to $r_0=1$, representing the initial perturbation scale; $\rho=0.9$, denoting the multiplicative decay factor; and $n=2$, specifying the decay interval in epochs. The learning rate was set to $\eta=10^{-4}$, the mini-batch size to $B=32$, and the number of epochs to 1000. All base optimizer hyperparameters were retained between the corresponding baseline and HMS configurations. Each configuration was evaluated over five repeated runs, and predictive performance was reported as the mean $\pm$ standard deviation of test MSE. Each dataset was partitioned into training and test subsets using an 80:20 ratio. For Yahoo Stock forecasting, the training and test subsets were constructed chronologically to preserve temporal ordering and prevent future observations from influencing model training.

\section{Quantitative Results and Analysis}
\label{sec:results}

The analysis examines training-loss trajectories and then compares predictive performance through test MSE. These quantities measure different aspects of optimization and the discussion also distinguishes empirical observations from the theoretical bounds established in Sections~\ref{sec:theory} and~\ref{sec:optimization_dynamics}.

\begin{figure*}[t]
  \centering
  \begin{subfigure}[b]{\textwidth}
    \centering
    \includegraphics[width=0.991\linewidth]{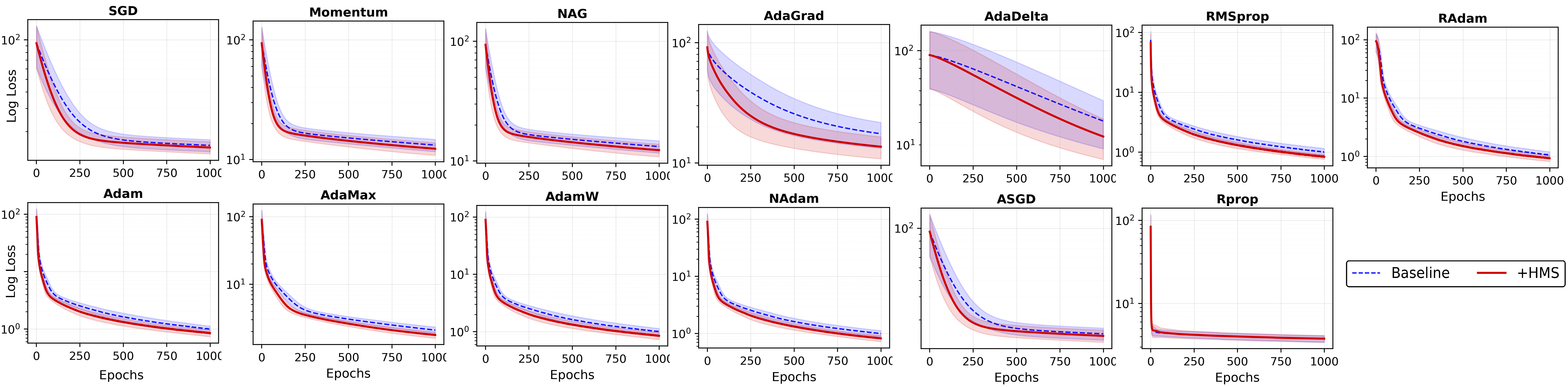}
    \caption{Boston Housing, MLP.}
    \label{fig:2a}
  \end{subfigure}
  \vspace{4pt}
  \begin{subfigure}[b]{\textwidth}
    \centering
    \includegraphics[width=0.991\linewidth]{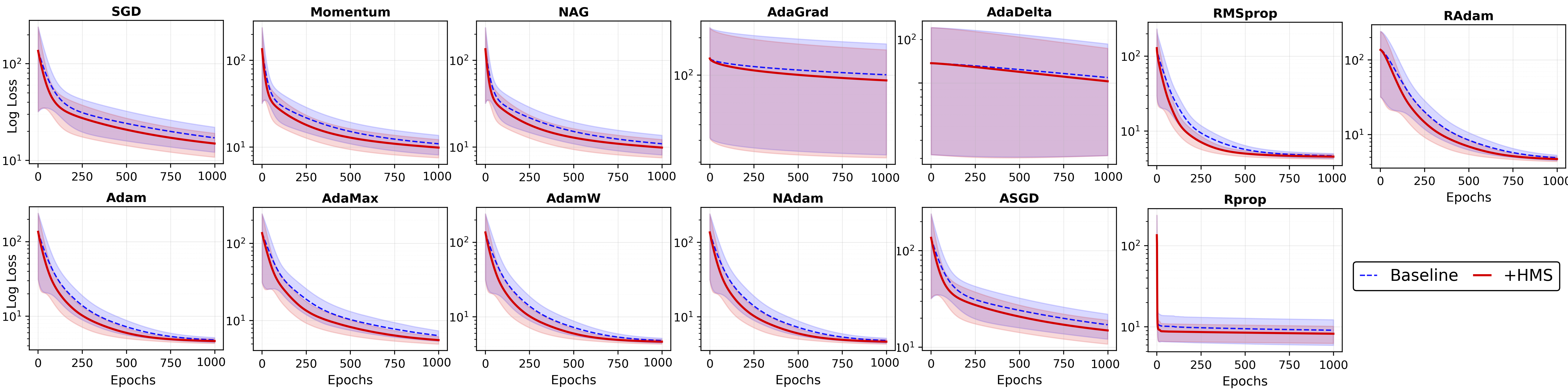}
    \caption{Boston Housing, LR.}
    \label{fig:2b}
  \end{subfigure}
  \vspace{4pt}
  \begin{subfigure}[b]{\textwidth}
    \centering
    \includegraphics[width=0.991\linewidth]{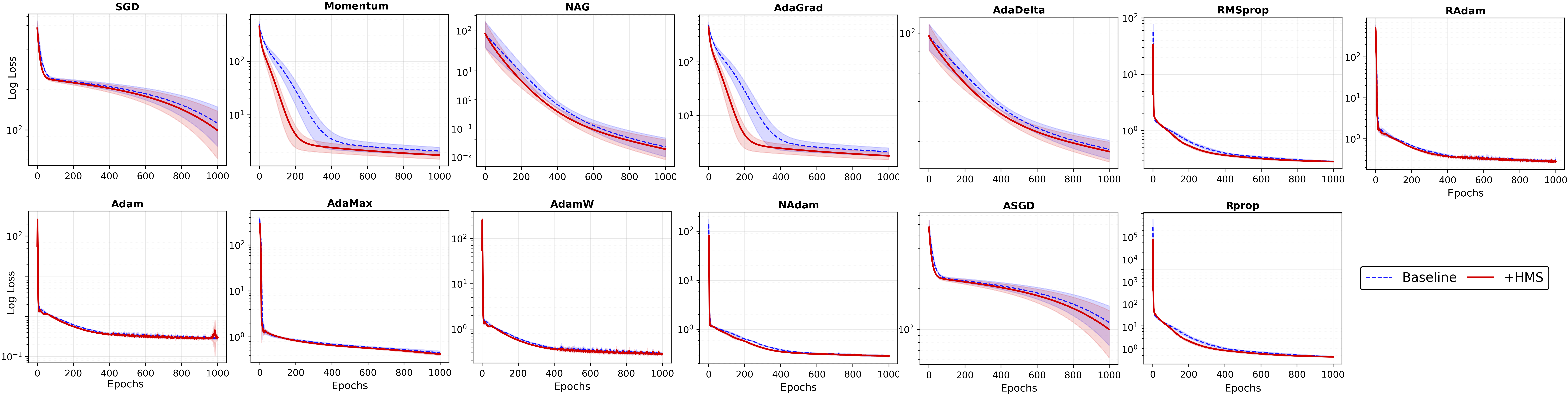}
    \caption{Yahoo Stock Forecasting, LSTM.}
    \label{fig:2c}
  \end{subfigure}
  \vspace{4pt}
  \begin{subfigure}[b]{\textwidth}
    \centering
    \includegraphics[width=0.991\linewidth]{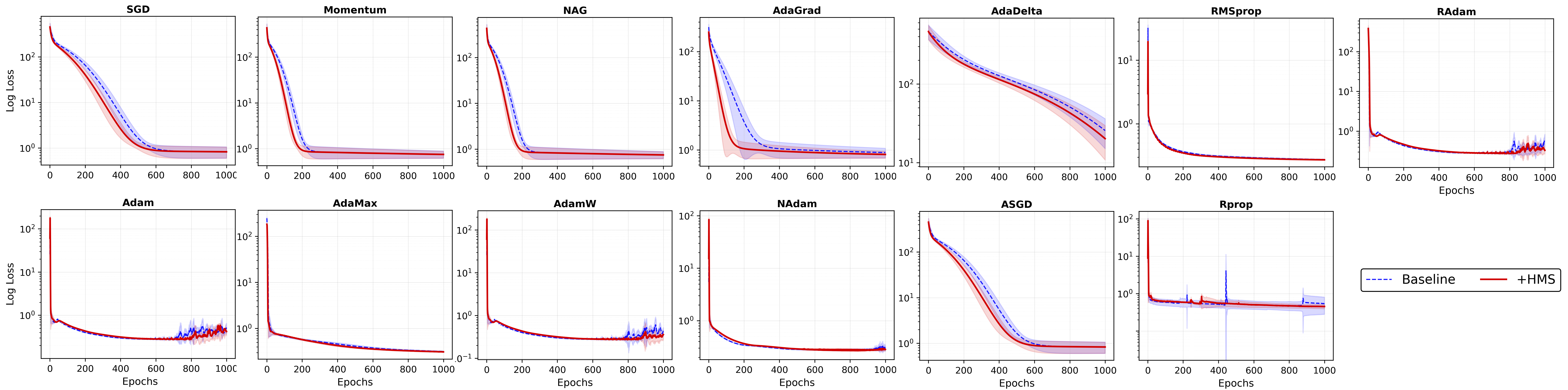}
    \caption{Yahoo Stock Forecasting, GRU.}
    \label{fig:2d}
  \end{subfigure}
  \caption{Training-loss trajectories of baseline (blue dashed) and HMS-enhanced (red solid) optimizers across regression architectures. Shaded regions show across-run dispersion; the vertical axes use logarithmic scaling.}
  \label{fig:2}
\end{figure*}

\subsection{Loss Convergence Behavior Analysis}
\label{subsec:convergence_results}

Figure~\ref{fig:2} compares the training-loss trajectories of the baseline optimizers and their HMS-enhanced counterparts on Boston Housing with a MLP and LR, and on Yahoo Stock Forecasting with LSTM and GRU networks. The solid red and dashed blue curves denote HMS-enhanced and baseline optimization, respectively. The shaded regions indicate dispersion across repeated runs. Because the axis scale is logarithmic, vertical separation reflects multiplicative rather than absolute differences in training loss. The curves are examined in terms of initial descent, progression toward a low-loss plateau, late-stage fluctuations, and between-run variability. \\[4pt]
\noindent
\textbf{Boston Housing with MLP and LR.} In Figure~\ref{fig:2a}, SGD, Momentum, NAG, and ASGD exhibit a pronounced initial decrease followed by a slower approach to a low-loss plateau. For these methods, the HMS curves generally remain below the corresponding baselines during the descent and plateau phases, indicating lower training loss at comparable epochs. The distinction is particularly visible for AdaGrad, whose gradual baseline descent and relatively broad shaded region contrast with a lower HMS trajectory. AdaDelta also decreases slowly across the training horizon, with a visible advantage for HMS but substantial dispersion in both variants. Adaptive methods including RMSprop, Adam, AdaMax, AdamW, NAdam, and RAdam show smaller, more sustained differences, whereas Rprop trajectories are nearly coincident.  

\begin{figure}[]
  \vspace{-5pt}
  \centering
  \includegraphics[width=0.325\textwidth]{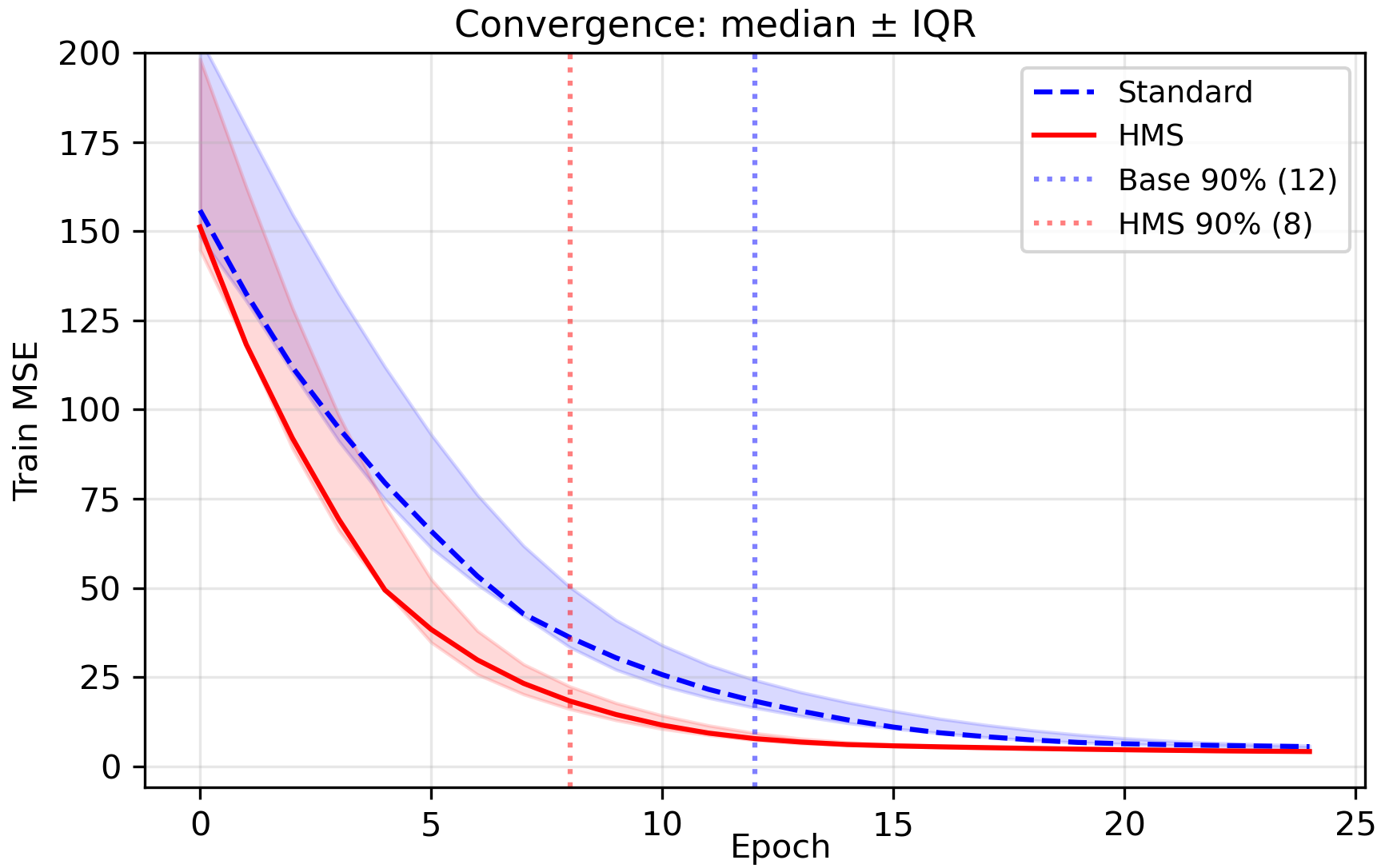}  
  \vspace{2pt}  
   \includegraphics[width=0.32\textwidth]{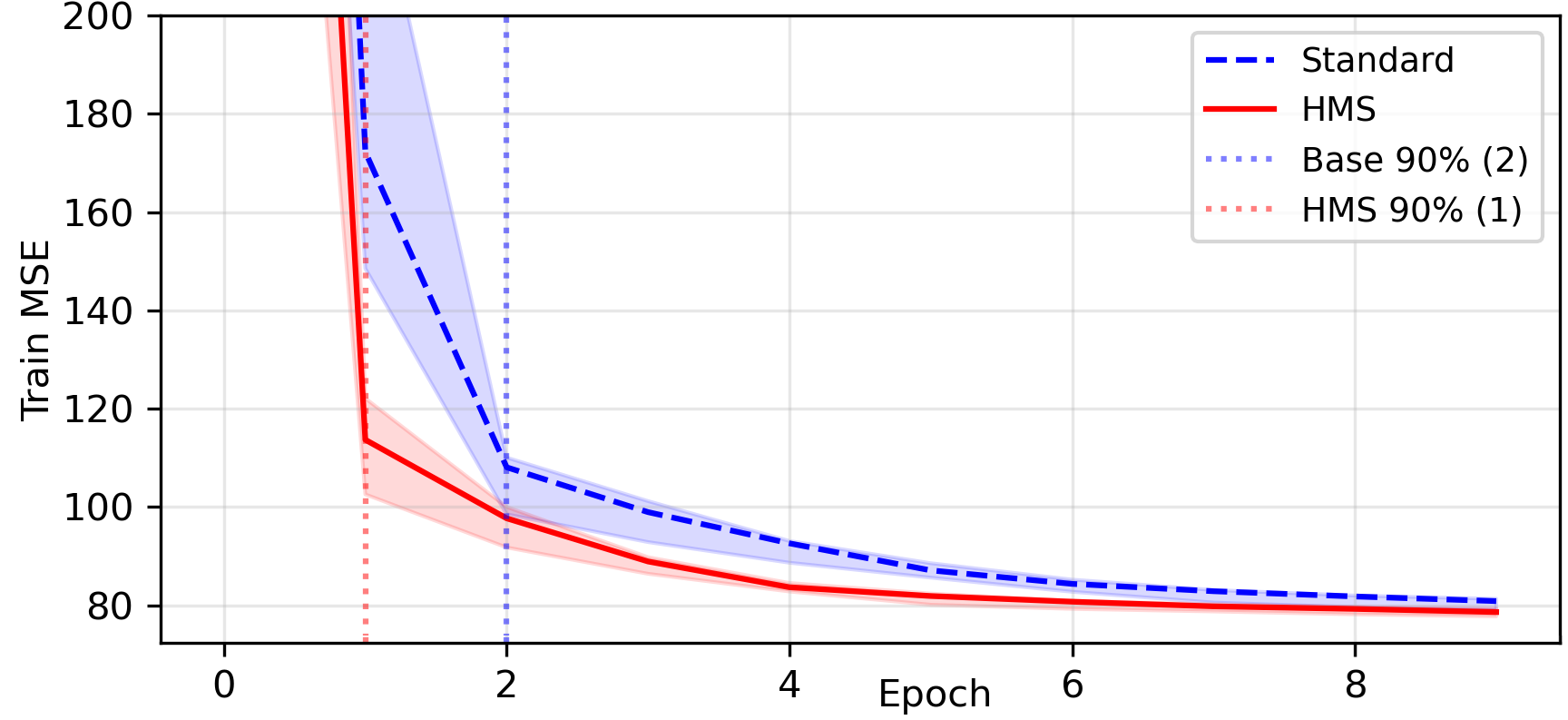}
  \caption{Run-aggregated convergence curves (median±IQR) for a representative strong-win (top) and near-neutral (bottom) setting; dashed vertical lines indicate epoch-to-90\% progress for base and HMS.}
  \label{fig:4}
  \vspace{-15pt}
\end{figure}

The LR experiment in Figure~\ref{fig:2b} exhibits related but architecture-dependent behavior. HMS is associated with lower trajectories for SGD, Momentum, NAG, ASGD, and several adaptive optimizers, particularly during the intermediate descent phase. For RMSprop and the Adam-family methods, both variants approach similar late-stage loss levels despite differences earlier in training. AdaGrad and AdaDelta retain comparatively high loss and wide dispersion, suggesting that their base update dynamics are not fully compensated by the HMS correction. The near-overlap of the Rprop curves provides another example in which HMS has little visible influence. Together, the Boston Housing plots indicate that HMS can modify the rate of loss reduction without uniformly changing the late-stage plateau of every optimizer. \\[4pt]
\textbf{Yahoo Stock Forecasting with LSTM and GRU.} The recurrent experiments in Figures~\ref{fig:2c} and~\ref{fig:2d} exhibit sharper transitions between descent phases and, for some optimizers, more noticeable late-epoch fluctuations. In the LSTM setting, Momentum and AdaGrad with HMS enter a low-loss regime visibly earlier than their respective baselines. NAG, AdaDelta, and ASGD follow more gradual descending trajectories, with HMS generally tracking below the baseline over substantial parts of training. In contrast, RMSprop, RAdam, Adam, AdaMax, AdamW, and NAdam show considerable overlap after their rapid initial loss reduction, indicating smaller observable reductions in the later stages.  

\begin{figure}
  \centering
  \includegraphics[width=0.4\textwidth]{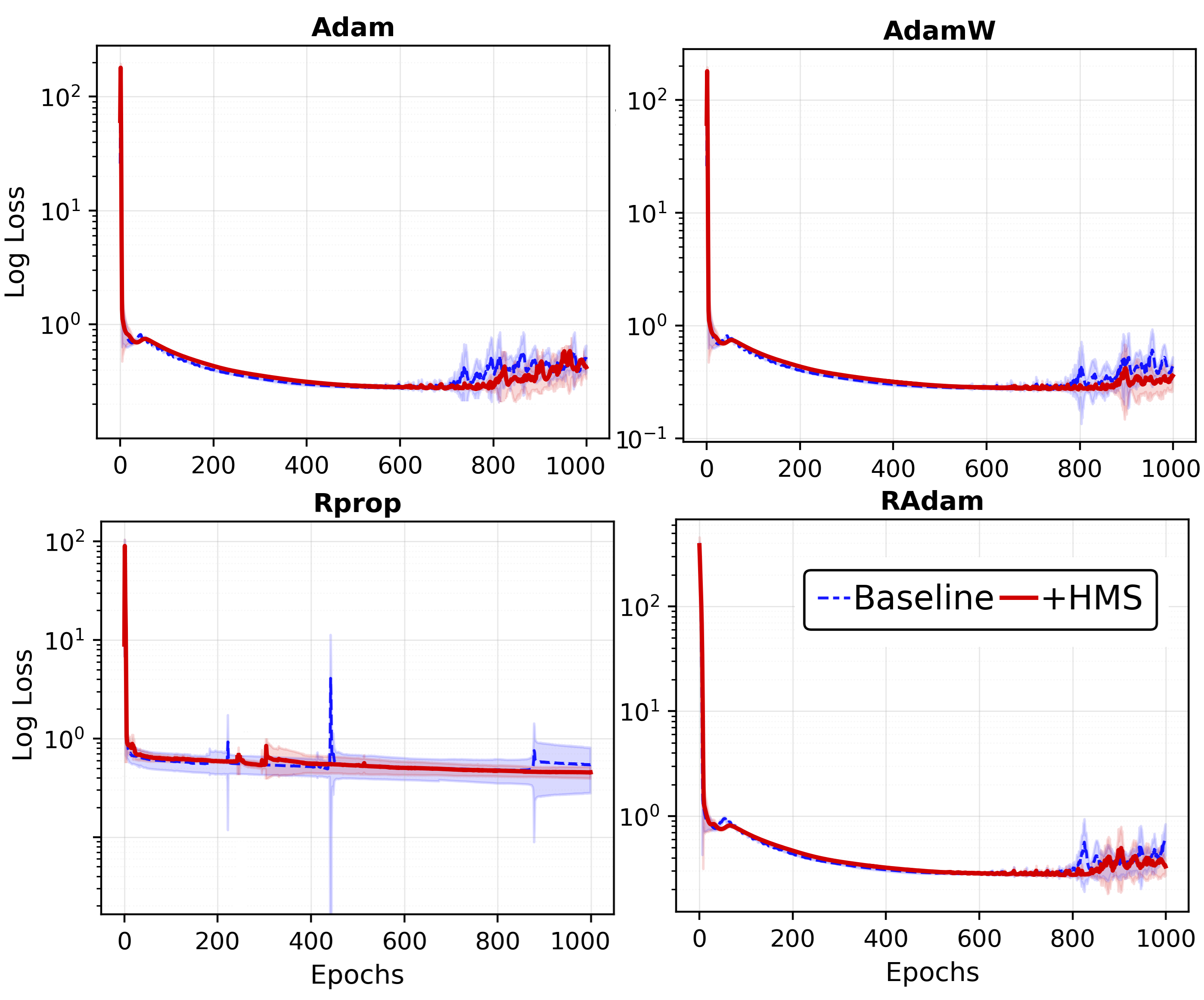}
  \caption{Run-aggregated convergence dynamics on time-series regression using GRU.}
  \label{fig:3} 
    \vspace{-15pt}
\end{figure} 

For GRU, HMS produces an earlier steep loss reduction for SGD, Momentum, NAG, and AdaGrad, followed by broadly similar low-loss plateaus for the two variants (Figure~\ref{fig:2d}). AdaDelta and ASGD exhibit slower, sustained decreases rather than an early plateau. In the later epochs, the RAdam, Adam, and AdamW plots contain visible loss fluctuations or spikes, and Rprop exhibits occasional isolated spikes. HMS curves appear to attenuate some excursions but do not eliminate them consistently. Thus, the GRU results offer evidence of improved training-loss in some configurations than a general guarantee of oscillation suppression. \\[5pt]
\textbf{Interpretation in relation to HMS theory.} The observed early- and intermediate-stage differences are consistent with the ability of the history-dependent perturbation in~\eqref{eq:hms_update} to alter successive candidate updates. The bound in~\eqref{eq:hms_perturbation_bound} limits the additional displacement, while the decay schedule in~\eqref{eq:hms_decay} progressively reduces its possible magnitude under the stated assumptions. Neither property predicts that the red curve must lie below the blue curve, that shaded bands must narrow, or that all optimizers will converge faster. Figure~\ref{fig:2} therefore supports an architecture- and optimizer-dependent empirical effect. HMS often improves the observed training-loss trajectory, with gains in some slowly descending configurations and limited differences or persistent fluctuations in others. Claims about generalization are evaluated separately using test MSE.    \\[5pt]
\textbf{HMS effect on oscillation.} The training-loss trajectories indicate that HMS
can influence the magnitude and frequency of loss
fluctuations in certain optimizer--model configurations.
As illustrated in Figure~\ref{fig:4}, adaptive optimizers
such as Adam, AdamW, RAdam, and Rprop exhibit visible
late-stage fluctuations in sequential regression.
HMS attenuates some of these fluctuations, although
the observed effect varies across optimizers and
training stages. The boundedness and decay properties established in Section~\ref{sec:theory} constrain the magnitude of the additional parameter displacement; however, the observed trajectories therefore provide empirical evidence of improved training behavior to emphasize stabilization
property of HMS.

In addition, Figure~\ref{fig:3} provides a run-aggregated view (median±IQR) for a representative strong-win case (top) and a near-neutral case (bottom). HMS reaches the epoch-to-90\% progress threshold earlier in the strong-win case (8 vs. 12 epochs), while showing similar timing in the near-neutral case (1 vs. 2 epochs). These two configurations illustrate that HMS can accelerate early loss reduction in some settings while producing comparatively small differences in others. The observed behavior depends on the underlying optimizer, model architecture, and training dynamics.

\begin{table*}[t!]
\centering 
\tiny  
\setlength{\tabcolsep}{3pt}  
\renewcommand{\arraystretch}{1}  
\caption{Test-set MSE (mean ± std) for LR, MLP, LSTM, and GRU across benchmark regression datasets (Boston Housing, Concrete Strength, Diabetes, Fuel Efficiency, Wine Quality, Yahoo Stock Forecasting, and Appliances Energy), comparing baseline SGD-based optimizers with their HMS-augmented counterparts. Lowest test loss values are highlighted in boldface.} 
\label{tab:2} 
\resizebox{\textwidth}{!}{%
\begin{tabular}{|l|cc|cc|cc|cc|cc|cc|cc|}
\hline
\multicolumn{1}{|c|}{}                                 & \multicolumn{2}{c|}{\textbf{Boston Housing}}                                                               & \multicolumn{2}{c|}{\textbf{Concrete Strength}}                                                            & \multicolumn{2}{c|}{\textbf{Diabetes}}                                                                     & \multicolumn{2}{c|}{\textbf{Fuel Efficiency}}                                                             & \multicolumn{2}{c|}{\textbf{Wine Quality}}                                                                   & \multicolumn{2}{c|}{\textbf{Yahoo Stock}}                                                                  & \multicolumn{2}{c|}{\textbf{Appliances Energy}}                                                              \\ \cline{2-15} 
\multicolumn{1}{|c|}{\multirow{-2}{*}{\textbf{Model}}} & \textbf{LR}                                                    & \textbf{MLP}                              & \textbf{LR}                                                    & \textbf{MLP}                              & \textbf{LR}                                                    & \textbf{MLP}                              & \textbf{LR}                                                   & \textbf{MLP}                              & \textbf{LR}                                                     & \textbf{MLP}                               & \textbf{LSTM}                                                  & \textbf{GRU}                              & \multicolumn{1}{c|}{\textbf{LR}}                                & \textbf{MLP}                               \\ \hline
\textbf{SGD}                                           & \multicolumn{1}{c|}{4.35±1.04}                                 & 4.32±0.65                                 & \multicolumn{1}{c|}{9.25±2.52}                                 & 9.16±0.39                                 & \multicolumn{1}{c|}{4.35±0.94}                                 & 4.85±0.56                                 & \multicolumn{1}{c|}{3.17±1.78}                                & 2.43±0.65                                 & \multicolumn{1}{c|}{23.07±1.65}                                 & 24.04±1.64                                 & \multicolumn{1}{c|}{292.64±77.20}                              & 7.25±1.17                                 & \multicolumn{1}{c|}{33.50±1.09}                                 & 34.42±0.56                                 \\ \hline
\textbf{SGD+HMS}                                       & \multicolumn{1}{c|}{3.8±0.77}                                  & 3.95±0.61                                 & \multicolumn{1}{c|}{8.71±2.33}                                 & 8.01±0.39                                 & \multicolumn{1}{c|}{3.16±0.86}                                 & 4.48±0.55                                 & \multicolumn{1}{c|}{2.41±1.21}                                & 1.13±0.58                                 & \multicolumn{1}{c|}{22.98±1.63}                                 & 21.98±1.64                                 & \multicolumn{1}{c|}{265.36±80.68}                              & 6.23±1.17                                 & \multicolumn{1}{c|}{33.48±1.09}                                 & 34.42±0.56                                 \\ \hline
\textbf{Momentum (M)}                                  & \multicolumn{1}{c|}{2.8±0.42}                                  & 3.44±0.52                                 & \multicolumn{1}{c|}{6.28±1.36}                                 & 7.09±0.51                                 & \multicolumn{1}{c|}{3.63±0.67}                                 & 4.24±0.55                                 & \multicolumn{1}{c|}{1.67±0.48}                                & 1.44±0.45                                 & \multicolumn{1}{c|}{23.20±1.24}                                 & 21.65±1.33                                 & \multicolumn{1}{c|}{20.69±1.11}                                & 6.95±1.11                                 & \multicolumn{1}{c|}{31.79±0.79}                                 & 33.55±0.64                                 \\ \hline
\textbf{M+HMS}                                         & \multicolumn{1}{c|}{2.54±0.35}                                 & 3.19±0.49                                 & \multicolumn{1}{c|}{5.81±1.15}                                 & 6.81±0.56                                 & \multicolumn{1}{c|}{3.42±0.6}                                  & 3.6±0.56                                  & \multicolumn{1}{c|}{1.17±0.35}                                & 1.21±0.41                                 & \multicolumn{1}{c|}{21.16±1.23}                                 & 19.58±1.31                                 & \multicolumn{1}{c|}{17.37±1.17}                                & 5.93±1.11                                 & \multicolumn{1}{c|}{31.78±0.79}                                 & 33.54±0.64                                 \\ \hline
\textbf{NAG}                                           & \multicolumn{1}{c|}{2.8±0.42}                                  & 3.44±0.52                                 & \multicolumn{1}{c|}{6.28±1.36}                                 & 7.09±0.51                                 & \multicolumn{1}{c|}{3.63±0.67}                                 & 4.24±0.55                                 & \multicolumn{1}{c|}{1.67±0.48}                                & 1.44±0.45                                 & \multicolumn{1}{c|}{23.20±1.24}                                 & 23.65±1.33                                 & \multicolumn{1}{c|}{20.69±1.11}                                & 5.95±1.11                                 & \multicolumn{1}{c|}{31.79±0.79}                                 & 33.55±0.64                                 \\ \hline
\textbf{NAG+HMS}                                       & \multicolumn{1}{c|}{2.54±0.35}                                 & 3.19±0.49                                 & \multicolumn{1}{c|}{5.81±1.15}                                 & 5.81±0.56                                 & \multicolumn{1}{c|}{3.42±0.6}                                  & 4.01±0.56                                 & \multicolumn{1}{c|}{1.17±0.35}                                & 1.21±0.41                                 & \multicolumn{1}{c|}{21.16±1.23}                                 & 21.58±1.31                                 & \multicolumn{1}{c|}{16.36±1.17}                                & 5.13±1.11                                 & \multicolumn{1}{c|}{31.78±0.79}                                 & 33.54±0.64                                 \\ \hline
\textbf{AdaGrad}                                       & \multicolumn{1}{c|}{25.39±20.01}                               & 4.56±1.00                                 & \multicolumn{1}{c|}{38.94±36.62}                               & 9.26±2.65                                 & \multicolumn{1}{c|}{22.02±14.84}                               & 4.49±0.72                                 & \multicolumn{1}{c|}{17.44±8.47}                               & 2.62±1.50                                 & \multicolumn{1}{c|}{207.85±156.89}                              & 22.05±1.25                                 & \multicolumn{1}{c|}{3.50±0.91}                                 & 4.14±1.36                                 & \multicolumn{1}{c|}{49.24±7.65}                                 & 32.78±1.00                                 \\ \hline
\textbf{AdaGrad+HMS}                                   & \multicolumn{1}{c|}{22.86±17.79}                               & 3.57±0.65                                 & \multicolumn{1}{c|}{36.15±33.51}                               & 7.25±0.65                                 & \multicolumn{1}{c|}{19.61±13.36}                               & 4.07±0.69                                 & \multicolumn{1}{c|}{16.03±7.95}                               & 1.68±0.83                                 & \multicolumn{1}{c|}{187.95±143.07}                              & 21.47±1.15                                 & \multicolumn{1}{c|}{2.87±1.44}                                 & 3.92±1.28                                 & \multicolumn{1}{c|}{47.06±5.80}                                 & 32.66±0.97                                 \\ \hline
\textbf{RMSprop}                                       & \multicolumn{1}{c|}{{\color[HTML]{000000} \textbf{1.37±0.22}}} & 0.87±0.14                                 & \multicolumn{1}{c|}{{\color[HTML]{000000} \textbf{4.57±0.29}}} & {\color[HTML]{000000} \textbf{1.98±0.16}} & \multicolumn{1}{c|}{{\color[HTML]{000000} \textbf{2.95±0.35}}} & {\color[HTML]{000000} \textbf{2.57±0.34}} & \multicolumn{1}{c|}{{\color[HTML]{000000} \textbf{0.81±0.2}}} & {\color[HTML]{000000} \textbf{0.60±0.09}} & \multicolumn{1}{c|}{{\color[HTML]{000000} \textbf{21.72±0.90}}} & {\color[HTML]{000000} \textbf{17.06±0.77}} & \multicolumn{1}{c|}{5.00±0.65}                                 & 4.74±0.57                                 & \multicolumn{1}{c|}{30.45±0.72}                                 & {\color[HTML]{000000} \textbf{23.29±1.06}} \\ \hline
\textbf{RMSprop+HMS}                                   & \multicolumn{1}{c|}{{\color[HTML]{000000} \textbf{1.14±0.22}}} & 0.53±0.12                                 & \multicolumn{1}{c|}{{\color[HTML]{000000} \textbf{3.17±0.2}}}  & {\color[HTML]{000000} \textbf{0.95±0.16}} & \multicolumn{1}{c|}{{\color[HTML]{000000} \textbf{2.47±0.33}}} & {\color[HTML]{000000} \textbf{2.03±0.34}} & \multicolumn{1}{c|}{{\color[HTML]{000000} \textbf{0.6±0.18}}} & {\color[HTML]{000000} \textbf{0.35±0.08}} & \multicolumn{1}{c|}{{\color[HTML]{000000} \textbf{18.72±0.90}}} & {\color[HTML]{000000} \textbf{15.69±0.11}} & \multicolumn{1}{c|}{4.10±0.93}                                 & 3.00±0.70                                 & \multicolumn{1}{c|}{30.42±0.61}                                 & {\color[HTML]{000000} \textbf{22.16±0.79}} \\ \hline
\textbf{AdaDelta}                                      & \multicolumn{1}{c|}{27.5±19.96}                                & 10.41±2.72                                & \multicolumn{1}{c|}{38.06±32.49}                               & 14.14±5.08                                & \multicolumn{1}{c|}{26.88±16.78}                               & 11.56±2.46                                & \multicolumn{1}{c|}{19.56±9.08}                               & 7.56±3.46                                 & \multicolumn{1}{c|}{37.18±9.38}                                 & 24.59±1.51                                 & \multicolumn{1}{c|}{486.94±44.88}                              & 75.89±23.88                               & \multicolumn{1}{c|}{30.45±0.72}                                 & 34.75±0.54                                 \\ \hline
\textbf{AdaDelta+HMS}                                  & \multicolumn{1}{c|}{25.9±18.36}                                & 8.57±1.85                                 & \multicolumn{1}{c|}{36.35±30.32}                               & 12.29±3.57                                & \multicolumn{1}{c|}{25.94±16.14}                               & 9.35±2.03                                 & \multicolumn{1}{c|}{18±8.83}                                  & 5.60±2.86                                 & \multicolumn{1}{c|}{36.74±9.14}                                 & 21.52±1.51                                 & \multicolumn{1}{c|}{452.93±45.71}                              & 63.17±22.05                               & \multicolumn{1}{c|}{43.04±3.04}                                 & 34.74±0.54                                 \\ \hline
\textbf{Adam}                                          & \multicolumn{1}{c|}{1.31±0.22}                                 & 0.55±0.13                                 & \multicolumn{1}{c|}{3.59±0.29}                                 & 1.9±0.14                                  & \multicolumn{1}{c|}{2.92±0.35}                                 & 3.52±0.31                                 & \multicolumn{1}{c|}{0.76±0.21}                                & 1.41±0.08                                 & \multicolumn{1}{c|}{19.72±0.90}                                 & 17.23±1.05                                 & \multicolumn{1}{c|}{2.81±0.75}                                 & 2.08±0.38                                 & \multicolumn{1}{c|}{{\color[HTML]{000000} \textbf{30.40±0.63}}} & 23.05±1.05                                 \\ \hline
\textbf{Adam+HMS}                                      & \multicolumn{1}{c|}{1.27±0.22}                                 & 0.55±0.13                                 & \multicolumn{1}{c|}{3.17±0.29}                                 & 0.99±0.16                                 & \multicolumn{1}{c|}{2.52±0.33}                                 & 2.63±0.33                                 & \multicolumn{1}{c|}{0.71±0.19}                                & 0.40±0.08                                 & \multicolumn{1}{c|}{19.72±0.90}                                 & 17.17±0.77                                 & \multicolumn{1}{c|}{2.13±1.12}                                 & 1.34±0.49                                 & \multicolumn{1}{c|}{{\color[HTML]{000000} \textbf{30.38±0.66}}} & 23.03±1.05                                 \\ \hline
\textbf{AdaMax}                                        & \multicolumn{1}{c|}{1.68±0.18}                                 & 0.75±0.17                                 & \multicolumn{1}{c|}{3.74±0.27}                                 & 3.27±0.08                                 & \multicolumn{1}{c|}{4.08±0.82}                                 & 2.63±0.33                                 & \multicolumn{1}{c|}{0.93±0.25}                                & 0.81±0.08                                 & \multicolumn{1}{c|}{19.75±0.91}                                 & 17.15±0.78                                 & \multicolumn{1}{c|}{{\color[HTML]{000000} \textbf{0.86±0.06}}} & {\color[HTML]{000000} \textbf{0.86±0.01}} & \multicolumn{1}{c|}{30.53±0.64}                                 & 25.81±0.70                                 \\ \hline
\textbf{AdaMax+HMS}                                    & \multicolumn{1}{c|}{1.49±0.19}                                 & 0.68±0.15                                 & \multicolumn{1}{c|}{3.5±0.27}                                  & 1.17±0.09                                 & \multicolumn{1}{c|}{3.83±0.73}                                 & 2.01±0.25                                 & \multicolumn{1}{c|}{0.84±0.23}                                & 0.40±0.08                                 & \multicolumn{1}{c|}{19.75±0.91}                                 & 16.22±0.87                                 & \multicolumn{1}{c|}{{\color[HTML]{000000} \textbf{0.55±0.06}}} & {\color[HTML]{000000} \textbf{0.36±0.02}} & \multicolumn{1}{c|}{30.52±0.64}                                 & 25.19±0.69                                 \\ \hline
\textbf{NAdam}                                         & \multicolumn{1}{c|}{1.31±0.22}                                 & {\color[HTML]{000000} \textbf{0.66±0.12}} & \multicolumn{1}{c|}{3.89±0.29}                                 & 0.99±0.13                                 & \multicolumn{1}{c|}{2.92±0.35}                                 & 3.54±0.34                                 & \multicolumn{1}{c|}{0.96±0.21}                                & 0.89±0.08                                 & \multicolumn{1}{c|}{19.72±0.90}                                 & 17.13±0.74                                 & \multicolumn{1}{c|}{6.55±7.39}                                 & 9.20±5.76                                 & \multicolumn{1}{c|}{30.41±0.63}                                 & 23.42±1.50                                 \\ \hline
\textbf{NAdam+HMS}                                     & \multicolumn{1}{c|}{1.27±0.22}                                 & {\color[HTML]{000000} \textbf{0.52±0.11}} & \multicolumn{1}{c|}{3.27±0.29}                                 & 0.97±0.14                                 & \multicolumn{1}{c|}{2.52±0.33}                                 & 2.60±0.30                                 & \multicolumn{1}{c|}{0.71±0.19}                                & 0.39±0.08                                 & \multicolumn{1}{c|}{19.72±0.90}                                 & 17.13±0.74                                 & \multicolumn{1}{c|}{6.38±4.08}                                 & 8.80±5.55                                 & \multicolumn{1}{c|}{30.38±0.65}                                 & 23.43±0.93                                 \\ \hline
\textbf{AdamW}                                         & \multicolumn{1}{c|}{1.31±0.22}                                 & 0.55±0.13                                 & \multicolumn{1}{c|}{3.59±0.29}                                 & 1.9±0.13                                  & \multicolumn{1}{c|}{2.92±0.35}                                 & 2.93±0.32                                 & \multicolumn{1}{c|}{0.96±0.21}                                & 0.89±0.08                                 & \multicolumn{1}{c|}{19.72±0.90}                                 & 18.98±0.74                                 & \multicolumn{1}{c|}{3.28±1.57}                                 & 1.18±0.20                                 & \multicolumn{1}{c|}{30.42±0.63}                                 & 23.53±1.04                                 \\ \hline
\textbf{AdamW+HMS}                                     & \multicolumn{1}{c|}{1.27±0.22}                                 & 0.55±0.14                                 & \multicolumn{1}{c|}{3.57±0.29}                                 & 0.99±0.16                                 & \multicolumn{1}{c|}{2.52±0.33}                                 & 2.33±0.34                                 & \multicolumn{1}{c|}{0.71±0.19}                                & 0.39±0.08                                 & \multicolumn{1}{c|}{19.72±0.90}                                 & 16.14±0.94                                 & \multicolumn{1}{c|}{3.02±1.58}                                 & 0.96±0.24                                 & \multicolumn{1}{c|}{30.39±0.66}                                 & 23.50±0.88                                 \\ \hline
\textbf{RAdam}                                         & \multicolumn{1}{c|}{1.34±0.21}                                 & 0.56±0.10                                 & \multicolumn{1}{c|}{4.59±0.29}                                 & 0.99±0.16                                 & \multicolumn{1}{c|}{2.67±0.36}                                 & 3.51±0.32                                 & \multicolumn{1}{c|}{0.89±0.22}                                & 0.89±0.08                                 & \multicolumn{1}{c|}{19.72±0.90}                                 & 17.21±0.92                                 & \multicolumn{1}{c|}{4.76±1.25}                                 & 2.03±0.26                                 & \multicolumn{1}{c|}{30.40±0.63}                                 & 23.40±1.17                                 \\ \hline
\textbf{RAdam+HMS}                                     & \multicolumn{1}{c|}{1.29±0.22}                                 & 0.54±0.09                                 & \multicolumn{1}{c|}{3.01±0.29}                                 & 0.99±0.15                                 & \multicolumn{1}{c|}{2.56±0.34}                                 & 2.59±0.31                                 & \multicolumn{1}{c|}{0.74±0.2}                                 & 0.39±0.08                                 & \multicolumn{1}{c|}{19.72±0.90}                                 & 17.21±0.92                                 & \multicolumn{1}{c|}{3.81±3.60}                                 & 1.20±0.62                                 & \multicolumn{1}{c|}{30.38±0.66}                                 & 23.26±0.56                                 \\ \hline
\textbf{ASGD}                                          & \multicolumn{1}{c|}{4.35±1.04}                                 & 4.12±0.65                                 & \multicolumn{1}{c|}{9.25±2.52}                                 & 8.16±0.39                                 & \multicolumn{1}{c|}{4.35±0.94}                                 & 4.55±0.56                                 & \multicolumn{1}{c|}{3.17±1.7}                                 & 2.83±0.65                                 & \multicolumn{1}{c|}{23.07±1.65}                                 & 24.04±1.64                                 & \multicolumn{1}{c|}{293.52±77.10}                              & 6.27±1.17                                 & \multicolumn{1}{c|}{33.51±1.09}                                 & 34.42±0.56                                 \\ \hline
\textbf{ASGD+HMS}                                      & \multicolumn{1}{c|}{3.8±0.77}                                  & 3.16±0.61                                 & \multicolumn{1}{c|}{8.71±2.33}                                 & 7.01±0.39                                 & \multicolumn{1}{c|}{4.16±0.86}                                 & 3.48±0.55                                 & \multicolumn{1}{c|}{2.41±1.21}                                & 2.13±0.58                                 & \multicolumn{1}{c|}{22.98±1.63}                                 & 21.98±1.64                                 & \multicolumn{1}{c|}{266.29±80.61}                              & 6.25±1.17                                 & \multicolumn{1}{c|}{33.48±1.09}                                 & 34.42±0.56                                 \\ \hline
\textbf{Rprop}                                         & \multicolumn{1}{c|}{2.13±0.4}                                  & 1.42±0.26                                 & \multicolumn{1}{c|}{4.24±0.53}                                 & 2.74±0.24                                 & \multicolumn{1}{c|}{3.38±0.69}                                 & 2.90±0.20                                 & \multicolumn{1}{c|}{1.03±0.32}                                & 1.50±0.09                                 & \multicolumn{1}{c|}{23.07±1.65}                                 & 19.36±0.87                                 & \multicolumn{1}{c|}{6.80±4.11}                                 & 7.57±4.22                                 & \multicolumn{1}{c|}{33.48±1.19}                                 & 32.01±0.71                                 \\ \hline
\textbf{Rprop+HMS}                                     & \multicolumn{1}{c|}{2.03±0.4}                                  & 1.11±0.26                                 & \multicolumn{1}{c|}{4.11±0.35}                                 & 1.96±0.27                                 & \multicolumn{1}{c|}{3.14±0.62}                                 & 2.60±0.22                                 & \multicolumn{1}{c|}{1.03±0.32}                                & 0.51±0.08                                 & \multicolumn{1}{c|}{21.81±1.55}                                 & 18.37±0.92                                 & \multicolumn{1}{c|}{5.89±12.45}                                & 7.09±4.95                                 & \multicolumn{1}{c|}{33.46±1.18}                                 & 31.04±0.74                                 \\ \hline
\end{tabular} }
\end{table*}

\begin{table*}[t!]
\centering  
\tiny  
\setlength{\tabcolsep}{3pt}  
\renewcommand{\arraystretch}{1}  
\caption{Test-set MSE (mean ± std) for LR, and MLP across benchmark regression datasets (Bike Sharing, California Housing, CT Slices, Kin8nm, Naval propulsion, Power Plant, Protein Structure), comparing baseline SGD-based optimizers with their HMS-augmented counterparts. Lowest test loss values are highlighted in boldface.} 
\label{tab:3} 
\resizebox{\textwidth}{!}{%
\begin{tabular}{|l|cc|cc|cc|cc|cc|cc|cc|}
\hline
\multicolumn{1}{|c|}{}                                 & \multicolumn{2}{c|}{\textbf{Bike Sharing}}                                           & \multicolumn{2}{c|}{\textbf{California Housing}}               & \multicolumn{2}{c|}{\textbf{CT Slices}}                       & \multicolumn{2}{c|}{\textbf{Kin8nm}}                         & \multicolumn{2}{c|}{\textbf{Naval propulsion}}                 & \multicolumn{2}{c|}{\textbf{Power plant}}                    & \multicolumn{2}{c|}{\textbf{Protein structure}}                   \\ \cline{2-15} 
\multicolumn{1}{|c|}{\multirow{-2}{*}{\textbf{Model}}} & \multicolumn{1}{c|}{\textbf{LR}}                                & \textbf{MLP}       & \multicolumn{1}{c|}{\textbf{LR}}         & \textbf{MLP}        & \multicolumn{1}{c|}{\textbf{LR}}         & \textbf{MLP}       & \multicolumn{1}{c|}{\textbf{LR}}        & \textbf{MLP}       & \multicolumn{1}{c|}{\textbf{LR}}          & \textbf{MLP}       & \multicolumn{1}{c|}{\textbf{LR}}        & \textbf{MLP}       & \multicolumn{1}{c|}{\textbf{LR}}          & \textbf{MLP}          \\ \hline
\textbf{SGD}                                           & \multicolumn{1}{c|}{73.46±1.41}                                 & 71.50±2.57         & \multicolumn{1}{c|}{95.83±2.79}          & 94.95±6.43          & \multicolumn{1}{c|}{82.35±0.76}          & 30.99±1.20         & \multicolumn{1}{c|}{3.18±1.78}          & 34.68±1.08         & \multicolumn{1}{c|}{211.95±4.15}          & 214.23±3.77        & \multicolumn{1}{c|}{16.40±3.62}         & 9.71±1.01          & \multicolumn{1}{c|}{600.54±12.76}         & 569.09±11.62          \\ \hline
\textbf{SGD+HMS}                                       & \multicolumn{1}{c|}{73.45±1.41}                                 & 71.45±2.57         & \multicolumn{1}{c|}{95.70±2.79}          & 94.65±6.17          & \multicolumn{1}{c|}{82.34±0.76}          & 30.91±1.21         & \multicolumn{1}{c|}{2.41±1.21}          & 34.48±1.04         & \multicolumn{1}{c|}{211.89±4.15}          & 214.21±3.77        & \multicolumn{1}{c|}{16.26±3.53}         & 9.65±0.99          & \multicolumn{1}{c|}{600.39±12.74}         & 568.85±11.57          \\ \hline
\textbf{M}                                             & \multicolumn{1}{c|}{73.11±1.24}                                 & 66.24±3.42         & \multicolumn{1}{c|}{90.37±2.87}          & 84.75±1.51          & \multicolumn{1}{c|}{80.66±0.82}          & 15.38±1.55         & \multicolumn{1}{c|}{1.37±0.48}          & 30.29±1.22         & \multicolumn{1}{c|}{206.86±3.82}          & 212.48±3.98        & \multicolumn{1}{c|}{11.26±1.18}         & 7.30±0.37          & \multicolumn{1}{c|}{702.92±28.41}         & 621.09±13.56          \\ \hline
\textbf{M+HMS}                                         & \multicolumn{1}{c|}{73.10±1.25}                                 & 66.14±3.45         & \multicolumn{1}{c|}{90.34±2.87}          & 84.70±1.51          & \multicolumn{1}{c|}{80.66±0.83}          & 15.34±1.55         & \multicolumn{1}{c|}{1.17±0.36}          & 30.20±1.24         & \multicolumn{1}{c|}{206.75±3.82}          & 212.42±3.99        & \multicolumn{1}{c|}{11.17±1.16}         & 7.26±0.36          & \multicolumn{1}{c|}{702.73±28.36}         & 620.68±13.47          \\ \hline
\textbf{NAG}                                           & \multicolumn{1}{c|}{73.11±1.24}                                 & 66.24±3.42         & \multicolumn{1}{c|}{90.36±2.87}          & 84.75±1.51          & \multicolumn{1}{c|}{80.66±0.82}          & 15.38±1.55         & \multicolumn{1}{c|}{1.37±0.48}          & 30.29±1.22         & \multicolumn{1}{c|}{206.86±3.82}          & 212.48±3.98        & \multicolumn{1}{c|}{11.26±1.18}         & 7.30±0.37          & \multicolumn{1}{c|}{797.03±104.73}        & 593.81±14.55          \\ \hline
\textbf{NAG+HMS}                                       & \multicolumn{1}{c|}{73.10±1.25}                                 & 66.14±3.45         & \multicolumn{1}{c|}{90.34±2.87}          & 84.70±1.50          & \multicolumn{1}{c|}{80.66±0.83}          & 15.34±1.55         & \multicolumn{1}{c|}{1.17±0.36}          & 30.20±1.24         & \multicolumn{1}{c|}{206.75±3.82}          & 212.41±3.99        & \multicolumn{1}{c|}{11.17±1.16}         & 7.26±0.36          & \multicolumn{1}{c|}{787.22±95.78}         & 591.58±14.75          \\ \hline
\textbf{AdaGrad}                                       & \multicolumn{1}{c|}{182.98±54.71}                               & 65.54±1.85         & \multicolumn{1}{c|}{286.67±97.89}        & 97.93±7.89          & \multicolumn{1}{c|}{121.98±5.78}         & 20.77±4.10         & \multicolumn{1}{c|}{17.45±8.47}         & 41.88±7.07         & \multicolumn{1}{c|}{388.71±118.16}        & 215.80±3.57        & \multicolumn{1}{c|}{451.48±369.59}      & 12.00±2.95         & \multicolumn{1}{c|}{558.17±8.88}          & 420.34±10.36          \\ \hline
\textbf{AdaGrad+HMS}                                   & \multicolumn{1}{c|}{176.70±52.05}                               & 64.93±1.92         & \multicolumn{1}{c|}{272.32±85.72}        & 94.65±6.16          & \multicolumn{1}{c|}{117.70±4.53}         & 19.38±3.57         & \multicolumn{1}{c|}{16.03±7.96}         & 38.65±5.85         & \multicolumn{1}{c|}{376.44±108.73}        & 215.32±3.56        & \multicolumn{1}{c|}{421.09±345.59}      & 11.06±2.51         & \multicolumn{1}{c|}{558.18±8.88}          & 417.45±7.89           \\ \hline
\textbf{RMSprop}                                       & \multicolumn{1}{c|}{73.02±1.25}                                 & 7.75±0.84          & \multicolumn{1}{c|}{82.46±1.22}          & 48.99±0.54          & \multicolumn{1}{c|}{80.89±1.05}          & \textbf{0.43±0.06} & \multicolumn{1}{c|}{\textbf{0.72±0.20}} & \textbf{4.96±0.22} & \multicolumn{1}{c|}{\textbf{183.65±2.90}} & 1.53±0.32          & \multicolumn{1}{c|}{7.00±0.33}          & 5.64±0.42          & \multicolumn{1}{c|}{558.04±9.05}          & \textbf{386.80±10.29} \\ \hline
\textbf{RMSprop+HMS}                                   & \multicolumn{1}{c|}{73.01±1.26}                                 & 7.53±0.47          & \multicolumn{1}{c|}{82.43±1.21}          & 48.79±0.48          & \multicolumn{1}{c|}{80.64±2.08}          & \textbf{0.40±0.21} & \multicolumn{1}{c|}{\textbf{0.68±0.19}} & \textbf{4.76±0.27} & \multicolumn{1}{c|}{\textbf{183.49±2.90}} & 1.47±1.64          & \multicolumn{1}{c|}{6.99±0.33}          & 5.70±0.51          & \multicolumn{1}{c|}{558.07±9.05}          & \textbf{385.22±9.51}  \\ \hline
\textbf{AdaDelta}                                      & \multicolumn{1}{c|}{151.46±45.43}                               & 76.08±4.30         & \multicolumn{1}{c|}{204.75±30.81}        & 125.13±14.92        & \multicolumn{1}{c|}{98.14±1.33}          & 42.68±2.54         & \multicolumn{1}{c|}{19.56±9.08}         & 52.19±4.80         & \multicolumn{1}{c|}{304.45±44.19}         & 217.13±3.47        & \multicolumn{1}{c|}{135.52±60.74}       & 15.16±2.79         & \multicolumn{1}{c|}{558.60±8.77}          & 397.15±9.56           \\ \hline
\textbf{AdaDelta+HMS}                                  & \multicolumn{1}{c|}{150.88±45.09}                               & 75.95±4.25         & \multicolumn{1}{c|}{204.19±30.60}        & 124.66±14.92        & \multicolumn{1}{c|}{98.08±1.33}          & 42.62±2.52         & \multicolumn{1}{c|}{18.90±8.84}         & 51.77±4.77         & \multicolumn{1}{c|}{303.68±44.03}         & 217.07±3.46        & \multicolumn{1}{c|}{134.66±60.35}       & 14.99±2.73         & \multicolumn{1}{c|}{558.63±8.77}          & 392.02±10.83          \\ \hline
\textbf{Adam}                                          & \multicolumn{1}{c|}{73.04±1.24}                                 & \textbf{7.40±0.48} & \multicolumn{1}{c|}{82.41±1.26}          & 48.75±0.73          & \multicolumn{1}{c|}{80.84±1.05}          & 0.46±0.15          & \multicolumn{1}{c|}{0.77±0.21}          & 4.90±0.17          & \multicolumn{1}{c|}{183.69±2.90}          & 0.15±0.08          & \multicolumn{1}{c|}{6.99±0.33}          & 5.53±0.33          & \multicolumn{1}{c|}{571.96±9.07}          & 533.95±9.08           \\ \hline
\textbf{Adam+HMS}                                      & \multicolumn{1}{c|}{73.00±1.26}                                 & \textbf{7.10±0.38} & \multicolumn{1}{c|}{82.37±1.25}          & 48.79±1.08          & \multicolumn{1}{c|}{80.89±1.16}          & 0.48±0.13          & \multicolumn{1}{c|}{0.72±0.20}          & 4.79±0.17          & \multicolumn{1}{c|}{183.54±2.91}          & 0.15±0.08          & \multicolumn{1}{c|}{6.99±0.33}          & 5.48±0.34          & \multicolumn{1}{c|}{571.86±9.06}          & 533.83±9.01           \\ \hline
\textbf{AdaMax}                                        & \multicolumn{1}{c|}{73.07±1.21}                                 & 9.03±0.94          & \multicolumn{1}{c|}{83.14±1.68}          & 52.58±1.10          & \multicolumn{1}{c|}{\textbf{80.21±0.90}} & 0.53±0.09          & \multicolumn{1}{c|}{0.94±0.26}          & 5.50±0.41          & \multicolumn{1}{c|}{197.66±3.20}          & 0.43±0.18          & \multicolumn{1}{c|}{7.01±0.33}          & 5.61±0.32          & \multicolumn{1}{c|}{571.96±9.07}          & 533.96±9.08           \\ \hline
\textbf{AdaMax+HMS}                                    & \multicolumn{1}{c|}{73.05±1.24}                                 & 8.89±0.98          & \multicolumn{1}{c|}{83.11±1.69}          & 52.50±1.33          & \multicolumn{1}{c|}{\textbf{80.02±0.90}} & 0.53±0.07          & \multicolumn{1}{c|}{0.84±0.24}          & 5.39±0.35          & \multicolumn{1}{c|}{197.47±3.20}          & 0.43±0.50          & \multicolumn{1}{c|}{7.00±0.33}          & 5.61±0.34          & \multicolumn{1}{c|}{571.86±9.06}          & 533.83±9.01           \\ \hline
\textbf{NAdam}                                         & \multicolumn{1}{c|}{73.04±1.24}                                 & 7.30±0.48          & \multicolumn{1}{c|}{82.41±1.26}          & 48.95±0.49          & \multicolumn{1}{c|}{80.70±0.89}          & 0.42±0.12          & \multicolumn{1}{c|}{0.77±0.21}          & 4.90±0.27          & \multicolumn{1}{c|}{183.69±2.90}          & \textbf{0.23±0.19} & \multicolumn{1}{c|}{\textbf{6.99±0.33}} & \textbf{5.55±0.33} & \multicolumn{1}{c|}{558.04±9.05}          & 388.48±11.11          \\ \hline
\textbf{NAdam+HMS}                                     & \multicolumn{1}{c|}{73.00±1.26}                                 & 7.21±0.33          & \multicolumn{1}{c|}{82.37±1.25}          & 48.47±1.15          & \multicolumn{1}{c|}{80.27±1.39}          & 0.42±0.13          & \multicolumn{1}{c|}{0.72±0.20}          & 4.81±0.13          & \multicolumn{1}{c|}{183.54±2.91}          & \textbf{0.14±0.06} & \multicolumn{1}{c|}{\textbf{6.99±0.33}} & \textbf{5.47±0.32} & \multicolumn{1}{c|}{558.07±9.05}          & 386.58±11.22          \\ \hline
\textbf{AdamW}                                         & \multicolumn{1}{c|}{{\color[HTML]{000000} \textbf{73.03±1.24}}} & 7.43±0.48          & \multicolumn{1}{c|}{\textbf{82.33±1.23}} & \textbf{48.25±0.97} & \multicolumn{1}{c|}{80.87±1.07}          & 0.55±0.10          & \multicolumn{1}{c|}{0.77±0.21}          & 4.80±0.20          & \multicolumn{1}{c|}{186.16±2.94}          & 0.17±0.18          & \multicolumn{1}{c|}{7.00±0.33}          & 5.50±0.31          & \multicolumn{1}{c|}{\textbf{558.04±9.05}} & 389.83±10.70          \\ \hline
\textbf{AdamW+HMS}                                     & \multicolumn{1}{c|}{{\color[HTML]{000000} \textbf{72.99±1.26}}} & 7.16±0.33          & \multicolumn{1}{c|}{\textbf{82.30±1.24}} & \textbf{48.04±1.43} & \multicolumn{1}{c|}{80.90±1.20}          & 0.47±0.07          & \multicolumn{1}{c|}{0.72±0.20}          & 4.69±0.16          & \multicolumn{1}{c|}{186.07±2.95}          & 0.17±0.10          & \multicolumn{1}{c|}{7.00±0.34}          & 5.50±0.34          & \multicolumn{1}{c|}{\textbf{558.01±9.05}} & 385.56±11.07          \\ \hline
\textbf{RAdam}                                         & \multicolumn{1}{c|}{73.04±1.24}                                 & 7.44±0.42          & \multicolumn{1}{c|}{82.41±1.26}          & 49.85±1.04          & \multicolumn{1}{c|}{80.84±1.05}          & 0.45±0.08          & \multicolumn{1}{c|}{0.81±0.22}          & 4.87±0.31          & \multicolumn{1}{c|}{183.74±2.90}          & 0.24±0.08          & \multicolumn{1}{c|}{6.99±0.33}          & 5.52±0.33          & \multicolumn{1}{c|}{558.20±9.27}          & 388.82±9.45           \\ \hline
\textbf{RAdam+HMS}                                     & \multicolumn{1}{c|}{73.00±1.26}                                 & 7.13±0.30          & \multicolumn{1}{c|}{82.37±1.25}          & 49.00±1.36          & \multicolumn{1}{c|}{80.81±1.16}          & 0.43±0.07          & \multicolumn{1}{c|}{0.75±0.21}          & 4.89±0.26          & \multicolumn{1}{c|}{183.62±2.91}          & 0.26±0.15          & \multicolumn{1}{c|}{6.99±0.33}          & 5.48±0.35          & \multicolumn{1}{c|}{558.22±9.24}          & 389.84±12.55          \\ \hline
\textbf{ASGD}                                          & \multicolumn{1}{c|}{73.47±1.41}                                 & 71.51±2.58         & \multicolumn{1}{c|}{95.86±2.79}          & 95.01±6.48          & \multicolumn{1}{c|}{82.36±0.76}          & 31.09±1.20         & \multicolumn{1}{c|}{3.18±1.78}          & 34.69±1.08         & \multicolumn{1}{c|}{211.95±4.15}          & 214.23±3.77        & \multicolumn{1}{c|}{16.40±3.62}         & 9.71±1.01          & \multicolumn{1}{c|}{608.68±16.37}         & 515.99±11.04          \\ \hline
\textbf{ASGD+HMS}                                      & \multicolumn{1}{c|}{73.45±1.41}                                 & 71.46±2.57         & \multicolumn{1}{c|}{95.73±2.79}          & 94.71±6.22          & \multicolumn{1}{c|}{82.35±0.76}          & 31.01±1.20         & \multicolumn{1}{c|}{2.41±1.22}          & 34.49±1.04         & \multicolumn{1}{c|}{211.89±4.15}          & 214.21±3.77        & \multicolumn{1}{c|}{16.26±3.53}         & 9.65±0.99          & \multicolumn{1}{c|}{606.38±14.38}         & 515.13±10.74          \\ \hline
\textbf{Rprop}                                         & \multicolumn{1}{c|}{74.88±1.42}                                 & 45.62±2.54         & \multicolumn{1}{c|}{90.22±3.38}          & 75.97±1.44          & \multicolumn{1}{c|}{84.04±1.09}          & 2.91±0.50          & \multicolumn{1}{c|}{1.00±0.33}          & 20.40±2.54         & \multicolumn{1}{c|}{216.87±3.89}          & 203.96±5.38        & \multicolumn{1}{c|}{18.78±6.52}         & 6.05±0.34          & \multicolumn{1}{c|}{600.40±12.74}         & 568.85±11.59          \\ \hline
\textbf{Rprop+HMS}                                     & \multicolumn{1}{c|}{74.16±1.53}                                 & 45.30±1.73         & \multicolumn{1}{c|}{90.37±3.64}          & 75.44±1.47          & \multicolumn{1}{c|}{84.01±1.30}          & 2.96±0.52          & \multicolumn{1}{c|}{1.03±0.33}          & 20.19±2.57         & \multicolumn{1}{c|}{216.89±4.03}          & 203.14±5.06        & \multicolumn{1}{c|}{18.54±6.37}         & 6.03±0.31          & \multicolumn{1}{c|}{600.25±12.72}         & 568.61±11.54          \\ \hline
\end{tabular} }
\end{table*}

\subsection{Performance Across Optimizers and Datasets}
\label{subsec:mse_results} 
Tables~\ref{tab:2} and~\ref{tab:3} report the test MSE, expressed as mean $\pm$ standard deviation over five runs, for 13 baseline optimizers and their HMS-enhanced counterparts across 14 regression datasets. The evaluation comprises 338 LR and MLP comparisons on 13 tabular benchmarks and 26 LSTM and GRU comparisons on Yahoo Stock forecasting, yielding 364 paired configurations. To quantify the relative performance improvement across datasets with different error scales, the percentage reduction in test MSE is calculated. 
Positive values indicate improved performance with HMS. \\[4 pt]
\noindent
\textbf{Classical and momentum-based optimizers:} The paired MSE values for SGD, Momentum, and NAG generally favor HMS, with reductions exceeding 8\% in multiple tasks. On Fuel Efficiency, SGD with HMS lowers MLP MSE from $2.43$ to $1.13$ (53.5\%), while Momentum and NAG each decrease LR MSE from $1.67$ to $1.17$ (29.9\%). For Boston Housing, Momentum reduces LR MSE from $2.80$ to $2.54$ (9.3\%), and SGD reduces MLP MSE from $4.32$ to $3.95$ (8.6\%). On Yahoo Stock forecasting, SGD with HMS decreases the LSTM and GRU test MSE by 9.3\% ($292.64$ to $265.36$) and 14.1\% ($7.25$ to $6.23$), respectively. These results indicate that the effect extends beyond adaptive gradient scaling, although the gains are smaller in several large tabular benchmarks.\\[4 pt]
\noindent
\textbf{Adaptive optimization methods:} HMS produces sizeable improvements for several adaptive methods, particularly on nonlinear regression tasks. For RMSprop, test MSE decreases from $0.60$ to $0.35$ (41.7\%) on Fuel Efficiency with MLP and from $4.57$ to $3.17$ (30.6\%) on Concrete Compressive Strength with LR. AdaGrad with HMS reduces MLP MSE from $2.62$ to $1.68$ (35.9\%) on Fuel Efficiency, while Adam decreases the corresponding MSE from $1.41$ to $0.40$ (71.6\%). On Concrete with MLP, the reduction is 64.2\% for AdaMax ($3.27$ to $1.17$) and 47.9\% for AdamW ($1.90$ to $0.99$). NAdam and RAdam also show substantial reductions on selected tasks: NAdam decreases Fuel Efficiency MLP MSE from $0.89$ to $0.39$ (56.2\%), whereas RAdam decreases Energy MLP MSE from $0.20$ to $0.05$ (75\%). \\[4 pt]
\noindent
\textbf{Averaging- and sign-based optimizers:} HMS also modifies the test performance of ASGD and Rprop. On Boston Housing with MLP, ASGD decreases MSE from $4.12$ to $3.16$ (23.3\%), whereas Rprop decreases MSE from $1.42$ to $1.11$ (21.8\%). On Fuel Efficiency with MLP, Rprop decreases MSE from $1.50$ to $0.51$ (66\%). AdaDelta, whose update rule uses accumulated gradient statistics, also benefits in some settings, including a reduction from $7.56$ to $5.60$ (25.9\%) on Fuel Efficiency with MLP. The variability in effect sizes across these optimizers supports HMS improvements. \\[4 pt]
\noindent
\textbf{Sequential forecasting:} The Yahoo Stock results indicate improvements for all 13 displayed LSTM and GRU pairs when compared using their rounded mean MSE values. The largest relative gain occurs for AdaMax with GRU, where MSE decreases from $0.86$ to $0.36$ (58.1\%); the corresponding LSTM error decreases from $0.86$ to $0.55$ (36\%). Adam with HMS decreases GRU MSE from $2.08$ to $1.34$ (35.6\%), and RMSprop decreases it from $4.74$ to $3.00$ (36.7\%). Although these results are encouraging, the forecasting protocol must be verified to ensure that temporal ordering is preserved before treating them as evidence of out-of-sample forecasting gains. \\[4 pt]
\noindent
\textbf{Aggregate performance:} Table~\ref{tab:4} summarizes the aggregate effect of HMS across 364 paired optimizer--dataset--model configurations. Based on the reported mean test MSE values, HMS achieves an average relative MSE reduction of approximately 8\% across the evaluation suite. This overall improvement is accompanied by substantial gains in selected configurations, particularly for nonlinear regression models, where several optimizer--dataset combinations exhibit reductions exceeding 30\% and, in some cases, 50\%. The median improvement is smaller than the mean, indicating that the overall average is influenced by configurations with particularly large relative reductions. Although HMS improvements are slightly moderate in some configurations, these findings demonstrate its potential to enhance predictive performance across multiple SGD-family optimizers and regression architectures.

\begin{table}[t]
\centering  
\scriptsize  
\caption{Overall impact of HMS across all evaluations.}
\label{tab:4}
\begin{tabular}{|l|c|} 
\hline
\multicolumn{1}{|c|}{\textbf{Metric}}     & \textbf{Value}  \\ \hline
Total optimizer x dataset x   model pairs & 364             \\ \hline
Win/Loss/Tie (\%)                         & 94.36/5.38/0.26 \\ \hline
Median relative improvement   (\%)        & 1.606           \\ \hline
Mean relative improvement   (\%)          & 8.220           \\ \hline
IQR of relative improvement   (\%)        & 9.783           \\ \hline
Configurations with reduced test-MSE SD (\%)              & 72.051          \\ \hline
Median relative reduction in test-MSE SD (\%)    & 1.432           \\ \hline
Significant wins (paired   test) $p<0.05$ & 335             \\ \hline
Significant wins after   BH-FDR $q<0.05$  & 307             \\ \hline
\end{tabular}

\end{table}

\subsection{Statistical Analysis}
Statistical comparisons were conducted using paired
$t$-tests across five repeated runs for each
optimizer--dataset--model configuration. Within each
run, the baseline optimizer and its HMS-enhanced
counterpart shared the same parameter initialization
and train/test partition. Let $d_{j,k}$ denote the paired test-MSE difference for configuration $j$ and run $k$, defined as $d_{j,k} = \mathrm{MSE}_{j,k}^{\mathrm{base}} 
- \mathrm{MSE}_{j,k}^{\mathrm{HMS}}$, where $k=1,\ldots,5$. For each configuration, a two-sided paired $t$-test was used to assess whether the mean paired difference deviated from zero. Positive mean differences indicate improved predictive performance with HMS. To account for multiple hypothesis testing, the Benjamini--Hochberg false discovery rate (BH-FDR) procedure was applied to the $p$-values from all 364 configurations. A configuration was statistically significant when its mean paired difference was positive and its adjusted $q$-value was below 0.05. Given the limited number of repeated runs and the potential dependence introduced by overlapping data partitions, the statistical findings are interpreted as exploratory evidence of performance differences.

\begin{figure*}[t!] 
  \centering
  \includegraphics[width=0.9\textwidth]{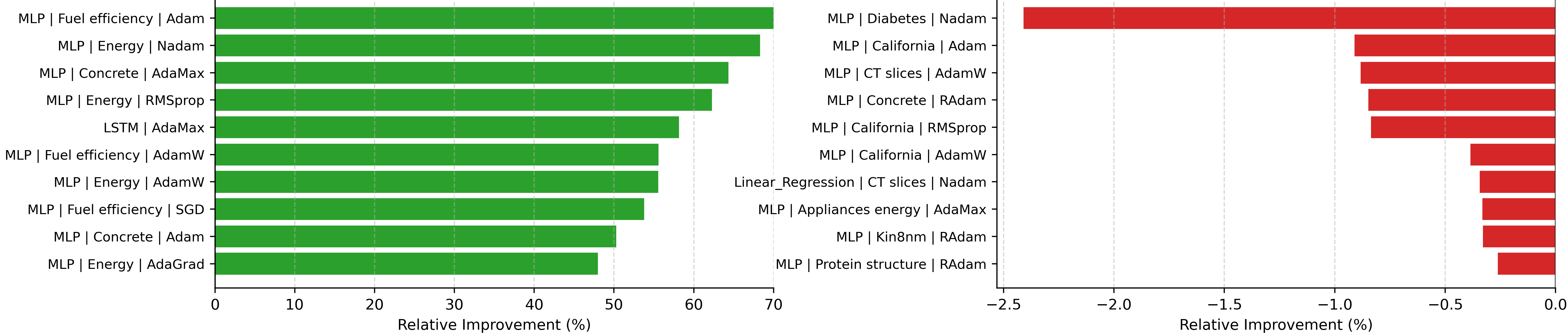}
  \caption{Largest BH-FDR-significant test-MSE reductions (left) and smallest improvements or degradations (right).}
  \label{fig:6}
  \vspace{-15pt}
\end{figure*} 

Across all 364 optimizer-dataset-model combinations, HMS yields 335 statistically significant improvements under the paired $t$-test ($p<0.05$), and 307 improvements remain significant after BH-FDR correction ($q<0.05$), indicating that the gains persist under multiple testing. Figure~\ref{fig:6} (left) highlights the largest BH-FDR-significant relative improvements, which concentrate in harder regimes (deep learning and time-series) and include substantial reductions in test error (e.g., Fuel Efficiency with Adam: -7.9\%; Energy with NAdam: -6.3\%; Concrete with AdaMax: -6.4\%; Yahoo Stock forecasting with AdaMax: -10\%/-12\% for LSTM/GRU). Figure~\ref{fig:6} (right) reports the smallest relative improvements; the worst-case degradation is small (-2.41\%) and is not significant after correction ($q$=0.17). Statistically significant losses are rare and limited in magnitude, appearing primarily on California Housing for Adam/RMSprop/AdamW ($ \Delta\approx$ -0.39\% to -0.91\%, $q<0.05$). Overall, failures are infrequent and substantially smaller than the strongest gains, supporting a favorable empirical risk profile. Collectively, these results provide robust evidence that HMS improves test performance in a statistically reliable manner while remaining non-intrusive in later training, consistent with the boundedness and vanishing-perturbation analysis in Section 4.
  
\subsection{Comparison with Trajectory-based Methods}
\label{subsec:hms_comparators}

To investigate the effectiveness of HMS relative to established parameter-trajectory methods, we considered AdaGrad with Lookahead, EMA, SWA, and HMS. AdaGrad was selected because the preceding experiments identified configurations with substantial prediction errors, providing an opportunity to examine further improvements. Moreover, its coordinate-wise adaptive learning-rate mechanism offers a suitable reference for evaluating whether HMS contributes beyond conventional gradient adaptation. The comparison considers Concrete Compressive Strength, Power Plant, and California Housing datasets using LR and MLP architectures. Based on the results reported in Table~\ref{tab:adagrad_lr_mlp_comparator_illustrative}, HMS reduced test MSE across all six dataset--architecture configurations. The reductions were 7.16\%, 6.73\%, and 5.01\% for LR, and 21.71\%, 7.83\%, and 3.35\% for MLP, on Concrete Strength, Power Plant, and California Housing, respectively. These findings are consistent with the broader improvements reported in Tables~\ref{tab:2} and \ref{tab:3}, indicating that HMS can complement AdaGrad across different regression models. 

\begin{table*}[t]
\centering
\caption{Illustrative comparison of AdaGrad, EMA, SWA, and HMS variants across regression datasets using LR and MLP models.  }
\label{tab:adagrad_lr_mlp_comparator_illustrative}
\scriptsize
\setlength{\tabcolsep}{5pt}
\renewcommand{\arraystretch}{1.3} 
\begin{tabular}{llccccc}
\toprule
Dataset & Model & AdaGrad & AdaGrad + Lookahead & AdaGrad + EMA & AdaGrad + SWA & AdaGrad + HMS \\
\midrule
\multirow{2}{*}{Concrete Strength}
& LR
& $38.94\pm36.62$
& $37.80\pm35.18$
& $38.50\pm35.91$
& $37.40\pm34.76$
& $\mathbf{36.15\pm33.51}$ \\
& MLP
& $9.26\pm2.65$
& $7.65\pm0.91$
& $8.20\pm1.34$
& $7.80\pm1.12$
& $\mathbf{7.25\pm0.65}$ \\
\midrule
\multirow{2}{*}{Power Plant}
& LR
& $451.48\pm369.59$
& $442.00\pm357.24$
& $435.00\pm351.67$
& $448.00\pm365.18$
& $\mathbf{421.09\pm345.59}$ \\
& MLP
& $12.00\pm2.95$
& $11.40\pm2.76$
& $11.90\pm2.88$
& $11.60\pm2.69$
& $\mathbf{11.06\pm2.51}$ \\
\midrule
\multirow{2}{*}{California Housing}
& LR
& $286.67\pm97.89$
& $280.00\pm92.45$
& $285.00\pm96.17$
& $277.00\pm89.86$
& $\mathbf{272.32\pm85.72}$ \\
& MLP
& $97.93\pm7.89$
& $96.50\pm7.21$
& $95.50\pm6.87$
& $97.50\pm7.64$
& $\mathbf{94.65\pm6.16}$ \\
\bottomrule
\end{tabular}%
\end{table*}

From a methodological perspective, the distinction lies in how historical parameter information influences subsequent updates. Lookahead periodically interpolates between fast and slow weights, whereas EMA and SWA aggregate parameter estimates over training iterations. HMS instead applies a coordinate-wise harmonic-mean correction to the candidate update without modifying the underlying gradient computation. As established in Section~\ref{sec:theory}, the perturbation magnitude is bounded by the current parameter magnitudes and its prescribed scaling factor, while the decay schedule ensures that the additional correction diminishes under the stated assumptions. 
\begin{figure}
    \centering
    \includegraphics[width=0.75\columnwidth]{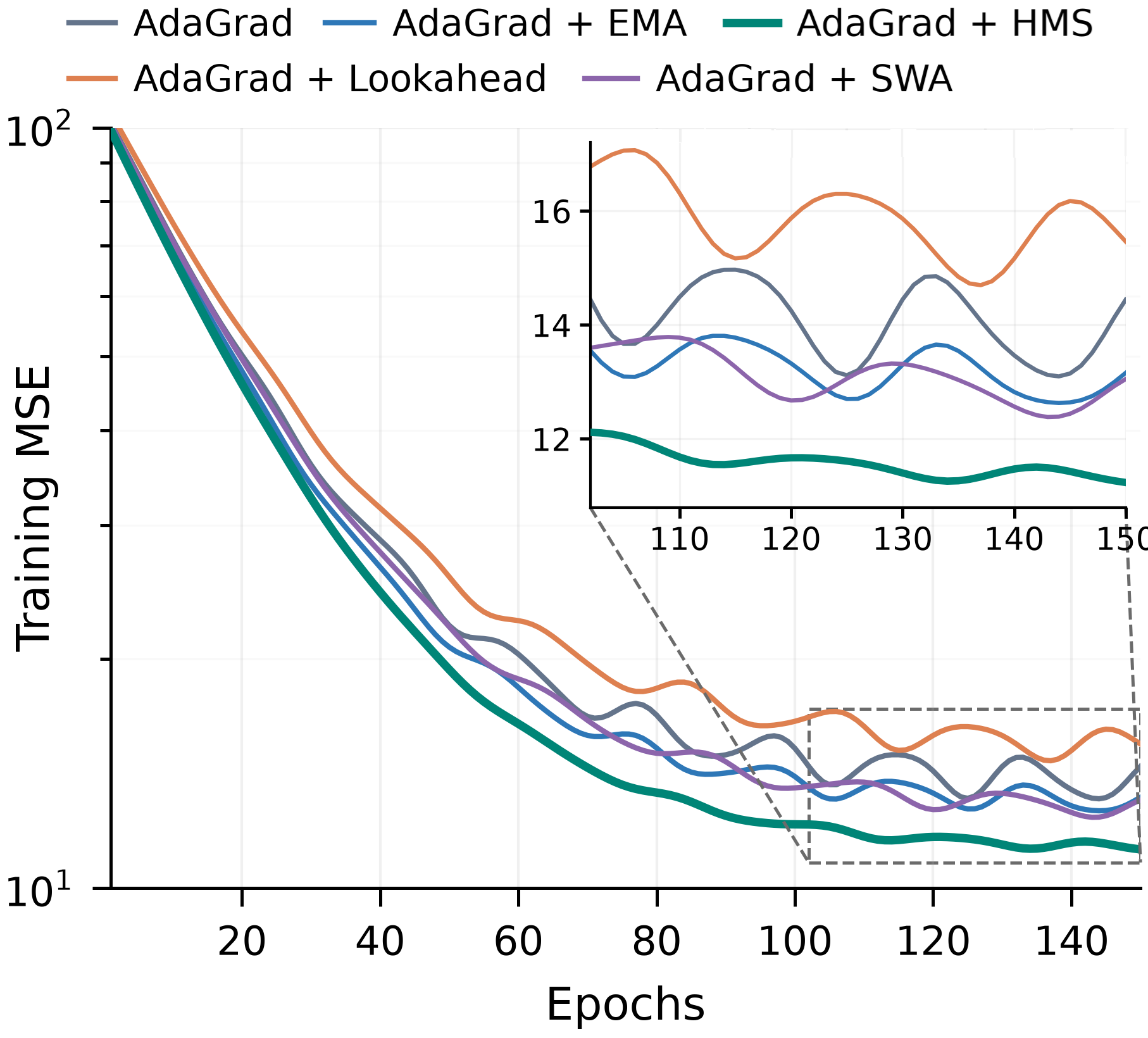}
\caption{Illustrative convergence of AdaGrad, Lookahead, EMA, SWA, and HMS on Concrete Strength with MLP. }    
    \label{fig:14}
    \vspace{-15pt}
\end{figure}
Figure~\ref{fig:14} illustrates the convergence behavior of AdaGrad and its Lookahead, EMA, SWA, and HMS variants on Concrete Compressive Strength using an MLP with a batch size of 16. In this illustrative comparison, all methods exhibit an initial reduction in training MSE, followed by progressively smaller changes as optimization proceeds. AdaGrad+HMS displays a lower late-stage loss and comparatively mild fluctuations, while the other methods exhibit moderate oscillations. The magnified region highlights these differences, suggesting that the harmonic-mean correction may facilitate more stable parameter updates. Unlike Lookahead, EMA, and SWA, which employ parameter interpolation or averaging, HMS applies a bounded coordinate-wise correction directly to the candidate update. This behavior is consistent with the perturbation bounds established in Section~\ref{sec:theory}.

\subsection{Ablation Study of HMS Correction}
\label{subsec:hms_ablations}
To investigate the contribution of harmonic-mean averaging to the proposed correction, we compared HMS with geometric-mean (GM), arithmetic-mean (AM), and step-only perturbations. The alternative corrections were evaluated using the same datasets, MLP, and experimental protocol described in Section~\ref{subsec:hms_comparators} with batch size 16. For consistency, the correction mechanism was varied while retaining the underlying optimizer and remaining training settings. The GM and AM corrections were defined as

\begin{equation}
\begin{aligned}
c_{t,i}^{\mathrm{GM}}=\sqrt{a_{t,i}b_{t,i}}-\min(a_{t,i},b_{t,i}), \\ c_{t,i}^{\mathrm{AM}}=\frac{a_{t,i}+b_{t,i}}{2}-\min(a_{t,i},b_{t,i}),
\end{aligned}
\label{eq:hms_mean_ablations}
\end{equation}
\noindent
where $a_{t,i}$ and $b_{t,i}$ denote the consecutive parameter magnitudes defined in Eq.~\eqref{eq:hms_magnitudes}. The corresponding coordinate-wise perturbations were constructed using the same directional indicator $s_{t,i}$ and perturbation scale $r_t$ as HMS:

\begin{equation}
\begin{aligned}
\Delta_{t,i}^{\mathrm{GM}}
=r_t s_{t,i}c_{t,i}^{\mathrm{GM}}, \quad \Delta_{t,i}^{\mathrm{AM}}
=r_t s_{t,i}c_{t,i}^{\mathrm{AM}}.
\end{aligned}
\label{eq:hms_alternative_perturbations}
\end{equation}
\noindent
Each alternative perturbation was added to the candidate parameters generated by the same base optimizer. The step-only perturbation was defined as
\begin{equation}
\Delta_{t,i}^{\mathrm{step}}
=\frac{r_t}{2}
(\widetilde{w}_{t+1,i}-w_{t,i}).
\label{eq:hms_step_ablation}
\end{equation}
\noindent
When the current and candidate parameters have the same sign, the arithmetic-mean perturbation coincides with the step-only perturbation. However, the two formulations can differ when
a parameter update crosses zero. For nonnegative parameter, the harmonic-mean correction satisfies $c_{t,i}^{\mathrm{HMS}}
\leq c_{t,i}^{\mathrm{GM}} \leq c_{t,i}^{\mathrm{AM}}$, where $c_{t,i}^{\mathrm{HMS}}=c_{t,i}$. This ordering concerns the signed scalar corrections rather than their absolute magnitudes, since the regularized HMS correction can become negative. As shown in Table~\ref{tab:hms_ablation_8020}, HMS achieved the lowest reported test MSE across the three evaluated regression datasets. On Concrete Strength, HMS reduced test MSE by 68.38\%, 65.39\%, and 68.42\% relative to GM, AM, and step-only perturbations, respectively. The corresponding reductions on Power Plant were 64.43\%, 63.26\%, and 60.64\%, while California Housing exhibited reductions of 27.91\%, 21.98\%, and 25.07\%, respectively. 
\begin{table}[t]
\centering
\caption{Ablation comparison of GM, AM, step-only perturbations, and HMS using MLP regression models based on test MSE.}
\label{tab:hms_ablation_8020}
\footnotesize
\setlength{\tabcolsep}{4pt}
\begin{tabular}{lcccc}
\toprule
Dataset & GM & AM & Step-only & HMS \\
\midrule
Concrete Strength
& $22.93$ & $20.95$ & $22.96$ & $\mathbf{7.25}$ \\
Power Plant
& $31.09$ & $30.10$ & $28.10$ & $\mathbf{11.06}$ \\
California Housing
& $131.30$ & $121.31$ & $126.31$ & $\mathbf{94.65}$ \\
\bottomrule
\end{tabular}
\end{table}
Averaging the relative reductions at the dataset-level, HMS achieved mean improvements of 53.57\%, 50.21\%, and 51.38\% over GM, AM and step-only perturbations. These results indicate that the correction formulation influences predictive performance.  

\subsection{Role of HMS Hyperparameters}
\label{subsec:hms_sensitivity}

The HMS correction is governed by four hyperparameters: the initial perturbation scale $r_0$, multiplicative decay factor $\rho$, decay interval $n$, and numerical stabilizer $\varepsilon$. As defined in \eqref{eq:hms_decay}, the perturbation scale follows the epoch-based geometric decay schedule $r_t=r_0\rho^{\lfloor e(t)/n\rfloor}$, where $e(t)$ denotes the number of completed epochs before iteration $t$. The parameter $r_0$ determines the initial scale of the correction, while $\rho\in(0,1)$ controls the multiplicative reduction and $n\geq1$ specifies the decay interval in epochs. Although HMS is applied at every mini-batch iteration, the perturbation scale remains constant between successive decay steps. Increasing $r_0$ proportionally increases the perturbation scale. Decreasing $\rho$ increases the multiplicative reduction at each decay event, whereas decreasing $n$ increases the frequency of decay events. For a fixed parameter pair, these changes influence the magnitude of the additional HMS perturbation. The parameter $\varepsilon>0$ regularizes the harmonic-mean denominator and influences the correction when consecutive parameter magnitudes are small. From an algorithmic perspective, these hyperparameters regulate the strength and persistence of the additional parameter update without modifying the gradient computation. The perturbation bound established in Section~\ref{sec:theory} ensures that the correction magnitude is controlled by $r_t$ and the current parameter magnitudes. Furthermore, the geometric decay schedule makes the perturbation summable under the bounded-trajectory and finite-iterations-per-epoch assumptions, ensuring that its contribution vanishes asymptotically. The choice of $r_0$, $\rho$, $n$, and $\varepsilon$ therefore determines the trade-off between the initial influence of HMS and the rate at which its correction diminishes during optimization. Mini-batch size ($B$) influences gradient variability and parameter-update trajectories. Under conditionally independent, unbiased gradients with bounded variance, larger mini-batches reduce gradient variance, while smaller batches may increase training-loss fluctuations. HMS introduces a coordinate-wise correction bounded by the smaller parameter magnitude and the scale $r_t$. Under the stated boundedness and decay assumptions, the HMS perturbation vanishes asymptotically.

\section{Conclusion}
\label{sec:conclusion}  

This paper presented HMS, a coordinate-wise harmonic-mean-based perturbation mechanism for SGD-family optimization methods. HMS modifies candidate parameter updates using information from the current and candidate parameter magnitudes without changing the underlying gradient computation or optimizer-specific update rules. The empirical evaluation considered 13 optimizers across 14 regression datasets using LR, MLP, LSTM, and GRU models, yielding
364 paired optimizer--dataset--model configurations. Across these configurations, HMS achieved an average relative reduction in test MSE of approximately 8\%, with improvements varying across datasets, optimizers, and model architectures. Several limitations remain. The empirical evaluation was restricted to regression tasks. Further investigations are needed to examine the sensitivity of HMS to its hyperparameters under other learning objectives. Future work will evaluate HMS in image classification, natural language processing, and large-scale representation learning.

\bibliographystyle{cas-model2-names}
\bibliography{cas-dc}

\end{document}